\documentclass{article}

\usepackage{arxiv}

\usepackage[numbers,sort&compress]{natbib}

\usepackage[utf8]{inputenc}
\usepackage[T1]{fontenc}
\usepackage{microtype}
\usepackage{nicefrac}

\usepackage{amsmath}
\usepackage{amsfonts}
\usepackage{amsthm}

\usepackage{graphicx}
\usepackage{booktabs}
\usepackage{subcaption}
\usepackage{wrapfig}
\usepackage{float}
\usepackage{xcolor}

\usepackage{algorithm}
\usepackage{algpseudocode}

\usepackage{titletoc}

\usepackage{url}
\usepackage{hyperref}

\newtheorem{definition}{Definition}
\newtheorem{theorem}{Theorem}
\newtheorem{lemma}{Lemma}

\title{Flow Equivariant State Space Model}

\renewcommand{\headeright}{}
\renewcommand{\undertitle}{}
\renewcommand{\shorttitle}{Flow Equivariant State Space Model}

\author{
Chengrong Ye$^{2}$,
Xinyan Gong$^{2,3}$,
Lingwei Zhang$^{2,3}$,
Yue Song$^{1}$\thanks{Denotes corresponding author.} \\
$^{1}$Tsinghua University,
$^{2}$Shanghai Jiao Tong University,
$^{3}$University of Michigan
}

\date{}

\begin{document}

\maketitle

\begin{abstract}

Selective state space models such as Mamba process data efficiently, but their recurrent state is updated at fixed spatial coordinates. As a result, evidence from a moving object can be accumulated across inconsistent locations rather than in the object's moving reference frame. To address this problem, we introduce Flow-SSM, a flow-equivariant selective state space model that lifts recurrent memory to candidate motion branches and transports each branch along its corresponding flow before applying the selective update. To handle real-world sequences where broad motion and local deformation often occur at different scales, we further introduce Hierarchical Flow-SSM, which organizes flow-aligned memory in a coarse-to-fine hierarchy rather than a single flat representation. We validate our architecture progressively: demonstrating exact transformation capture on Moving and Rotating MNIST, interpretable flow structures on KTH action videos, improved prediction on UCF-101 natural videos with unconstrained motion, and the necessity of our multi-scale design for complex forecasting on the SEVIR weather dataset. Beyond merely improving predictive accuracy, our analyses confirm that the explicit flow alignment and hierarchical communication contribute measurably to the observed gains. These results support transported recurrence as an effective inductive bias for spatiotemporal sequence modeling. Code of this paper is available at \url{https://github.com/ycr-sjtu05/Flow-Equivariant-State-Space-Model}.
\end{abstract}

\section{Introduction}
\label{sec:intro}

Natural sequences are not just ordered collections of independent snapshots.
A moving object in a video, a rotating digit, or a drifting storm system is often
better described as an underlying signal transported over time~\cite{srivastava2015unsupervised, shi2015convolutional, wu2021motionrnn}. This suggests a foundational principle for modeling dynamic sequential data: recurrent memory should be accumulated along the motion trajectories of the underlying signal, rather than at static coordinates. 

This perspective reveals a concrete limitation of modern state space models such
as Mamba~\cite{gu2023mamba}, which builds on a line of efficient SSM sequence
models~\cite{gu2021lssl,gu2022s4,smith2023s5,dao2024mamba2}. Consider a simple
translated sequence \(x_t(p)=x_0(p-vt)\). A standard spatial SSM recurrence
stores hidden memory \(h_t(p)\) at fixed spatial coordinates, so the same
coordinate observes different parts of the moving object over time. Consequently,
temporal evidence for one object may be accumulated across inconsistent spatial
locations, producing disconnected traces in memory. Our Flow-SSM addresses this mismatch by lifting Mamba's state to $h_t(\nu, p)$ over candidate motion trajectories $\nu$, then transporting each memory slice along its trajectory before the selective update. Crucially, accumulating memory along trajectories reveals a deep connection to symmetry: when an input signal undergoes a global motion shift, its accumulated memory traces are not distorted across fixed coordinates, but simply shift intact across trajectory branches. Thus, trajectory-aligned recurrence naturally achieves flow equivariance ~\cite{keller2025fernn, bronstein2021gdl, cohen2018spherical, bekkers2018roto, worrall2019deep, sosnovik2020scale} while preserving SSM's input-dependent dynamics.

However, a flat lifted representation over all positions and all candidate velocities is unnecessarily rigid for real-world dynamics, since real-world motion often exhibits scale-dependent behavior, with distinct dynamical characteristics at the macro and micro levels
We therefore introduce Hierarchical Flow-SSM as a coarse-to-fine version of Flow-SSM. The model maintains states across matched levels of velocity and spatial resolution, pairing coarser spatial grids with broader velocity bins so that coarse levels track global motion patterns with fewer flow hypotheses while fine levels resolve local residual motion. Cross-scale messages are
restricted to equivariant communicators~\cite{cohen2019general},
so information can move across levels without breaking the flow structure. This
hierarchical construction connects to broader ideas in geometric deep learning
and equivariant hierarchy~\cite{bronstein2021gdl,han2022equivariant}.

We evaluate the proposed models across increasingly realistic settings. On Moving
and Rotating MNIST~\cite{srivastava2015unsupervised,keller2025fernn}, Flow-SSM
reduces forecasting error under controlled translation and rotation flows. On KTH
action recognition~\cite{schuldt2004recognizing,keller2025fernn} with induced
camera motion, it improves classification accuracy and its velocity branches show
stronger alignment with the ground truth motion. On UCF-101 natural-video prediction~\cite{soomro2012ucf101}, Flow-SSM outperforms Mamba and FERNN~\cite{keller2025fernn}, with larger gains on high-motion sequences where motion is not constrained to predefined velocity branches. On SEVIR weather
forecasting~\cite{veillette2020sevir}, Hierarchical Flow-SSM achieves best forecasting scores among the evaluated baselines, and probing analyses further show that cross-scale messages improve the prediction. Overall, Flow-SSM replaces
order-only recurrence with transported recurrence over candidate motion branches,
providing a selective state space model whose memory update explicitly follows
the modeled flow.

\section{Method}
\label{sec:method}
\subsection{Preliminaries}

\subsubsection{Standard State Space Model}

A simplified discrete selective state space update, following mamba~\cite{gu2023mamba, dao2024mamba2}, has the form
\begin{equation}
h_{t+1}=\bar A_t h_t+\bar B_t x_t,
\qquad
y_t=C_t h_t+D_t x_t,
\end{equation}
where the discretized parameters \(\bar A_t,\bar B_t,C_t,D_t\) are generated
from the input $x_t$. Yet it does not
imply geometric consistency when processing flowing sequential data: The recurrence in Eq.~(1) accumulates memory at fixed spatial positions along temporal order, rather than following the spatial trajectory of a moving signal.

\subsubsection{Flow Equivariance Formalized via Lie Algebra}
To formalize trajectory-aligned memory accumulation across general motions (\emph{e.g.,} translations and rotations), we use Lie groups and Lie algebras as a formal mathematical language to parameterize continuous trajectories~\cite{keller2025fernn}.

Let a Lie group \(G\) act on a spatial domain \(X\) as an action of group ~\cite{cohen2018spherical,cohen2019general,bronstein2021gdl} and \(x_t \in \mathcal F(X;\mathbb R^C)\) denote a frame at time \(t\), where
\(x_t(p)\in\mathbb R^C\) is the signal value at spatial position \(p\in X\).
For a group element \(g\in G\), the induced left action on a signal is defined by
pulling back spatial coordinates:
\[
(g\cdot x_t)(p) := x_t(g^{-1}\cdot p), \qquad p\in X .
\]
Intuitively, as the signal moves under $g$, the value arriving at position $p$ is read from its upstream location $g^{-1} \cdot p$ prior to the motion.

Let \(\mathfrak g\) be the commutative Lie algebra of \(G\), and let
\(V\subseteq \mathfrak g\) denote the set of commuting generators,
such as velocities. For a generator \(\nu\in V\), we write
\[
\phi_t(\nu)=\exp(t\nu)\in G
\]
as the cumulative transformation after time \(t\). Since $V$ is commutative, the flow satisfies:
\[
\phi_s(\nu)\cdot\phi_t(\nu)=\phi_{s+t}(\nu),
\qquad
\phi_t(\nu_1)\cdot\phi_t(\nu_2)=\phi_t(\nu_1+\nu_2).
\]

The action of this flow on an entire sequence \(x_{0:T-1}\) is defined
frame-wise as
\[
(\phi(\nu)\cdot x)_t(p)
:=
x_t\!\left(\phi_t(\nu)^{-1}\cdot p\right).
\]
Here, the Lie algebra generator $\nu \in V$ formalizes a constant-velocity trajectory $\phi_t(\nu) = \exp(t\nu)$. A model that accumulates memory along trajectories should respond consistently when the entire sequence is transported along $\nu$, a property formalized as Flow Equivariance:

\begin{definition}[Flow Equivariance~\cite{keller2025fernn}]
A sequence model \(\Phi\) is \emph{flow equivariant} with respect to a set
of generators \(V\) if, for any \(\nu\in V\), applying the
corresponding flow to the input sequence commutes with applying the model:
\[
\Phi[\phi(\nu)\cdot x]
=
\phi(\nu)\cdot \Phi[x],
\qquad \forall \nu\in V .
\]
\end{definition}

\subsection{Flow Equivariant State Space Model}

\subsubsection{Flow-SSM Components}

\begin{figure}
    \centering
    \includegraphics[width=1.0\linewidth]{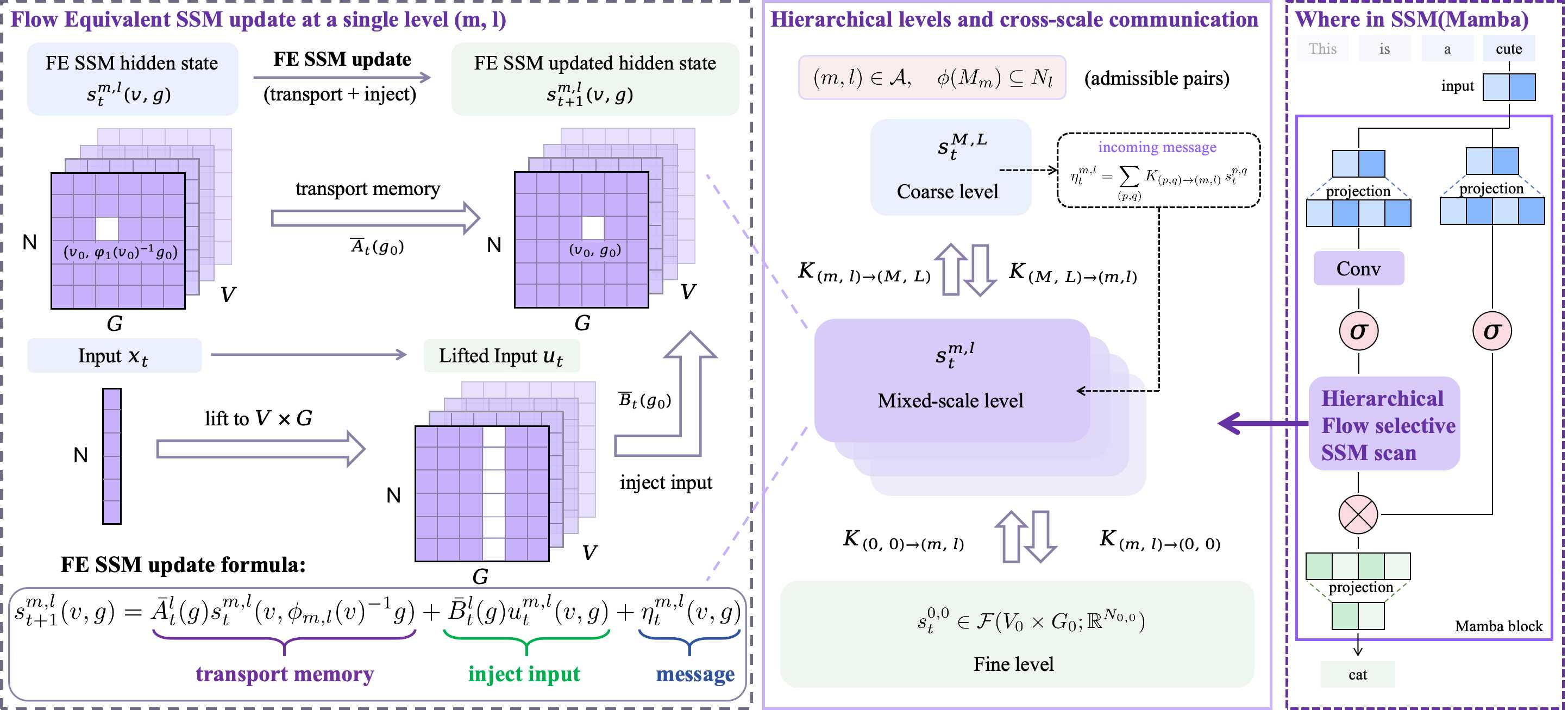}
    \caption{Overview of Hierarchical Flow-SSM.
\textbf{Left:} The input $x_t$ is first lifted to the lifted space $V\times G$, producing the lifted input $u_t$. The recurrent hidden state $s_t^{m,\ell}(v,g)$ is then transported along the one-step quotient flow, so each branch reads memory from $(v,\phi_{m,\ell}(v)^{-1}g)$. Finally, the selective SSM update combines transported memory, injected lifted input and cross-scale message $\eta_t^{m,\ell}(v,g)$. 
\textbf{Middle:} hierarchical organization of lifted states across admissible pairs $(m,\ell)\in\mathcal A$. Coarse levels capture global transport, while fine levels refine local details at higher spatial resolution. Cross-scale communicators $K_{(p,q)\rightarrow(m,\ell)}$ exchange information between levels while preserving flow equivariance. 
\textbf{Right:} integration into a standard SSM (Mamba) block, where the proposed hierarchical flow selective SSM scan replaces the conventional order-only selective SSM layer.
}
    \label{fig:method}
\end{figure}

To accumulate Mamba's memory along signal trajectories, we modify its static recurrence into a trajectory-aligned scan across moving reference frames (see Figure~\ref{fig:method}). Each reference frame is indexed by a candidate trajectory generator $\nu$, whose recurrent memory is transported along $\phi_1(\nu)$ before receiving the selective update. To ensure that spatial features and selective gates themselves respect spatial geometry, we build them from standard $G$-equivariant maps~\cite{cohen2018spherical,cohen2019general}.

\begin{definition}[\(G\)-Equivariant Map]
Let \(G\) act on the input domain \(X\) and output domain \(Y\). The induced
actions on input fields \(x\in\mathcal F(X;\mathbb R^C)\) and output fields
\(f\in\mathcal F(Y;\mathbb R^D)\) are defined by
\[
(g_0\cdot x)(p):=x(g_0^{-1}\cdot p),
\qquad
(g_0\cdot f)(q):=f(g_0^{-1}\cdot q),
\]
where \(p\in X\), \(q\in Y\), and \(g_0\in G\). A map
\[
\Gamma:\mathcal F(X;\mathbb R^C)\to\mathcal F(Y;\mathbb R^D)
\]
is \emph{\(G\)-equivariant} if
\[
\Gamma(g_0\cdot x)=g_0\cdot \Gamma(x),
\qquad \forall g_0\in G.
\]
Equivalently, in pointwise form,
\[
\Gamma(g_0\cdot x)(q)
=
\Gamma(x)(g_0^{-1}\cdot q),
\qquad \forall g_0\in G,\ q\in Y.
\]
\end{definition}

Now we build our model part by part.

\paragraph{Input lifting.}

We first lift each input frame from the spatial domain to the product space \(V\times G\), analogous to lifting operations in group-equivariant networks~\cite{cohen2018spherical,bekkers2018roto}. This is done by a simple \(V\)-shared lift:
\[
u_t(\nu,g):=\Gamma_{\mathrm{in}}(x_t)(g),
\]
where \(\Gamma_{\mathrm{in}}\) is a \(G\)-equivariant network. This lift injects the same local evidence into every reference frame. A more expressive flow-aligned temporal lift is discussed in Appendix~\ref{app:disc_and_lifts}.

\paragraph{Lifted state space.}
After lifting the input, Flow-SSM maintains recurrent memory on the same product space of flow generators and spatial locations. Instead of using a single order-indexed hidden state, we define a dual order-indexed hidden state as
\[
s_t \in \mathcal F(V\times G;\mathbb R^N), 
\qquad 
s_t(\nu,g)\in \mathbb R^N .
\]
Here \(\nu\in V\) indexes a candidate moving reference frame, while \(g\in G\) indexes spatial position. Intuitively, each \(\nu\)-slice stores the memory of the sequence as seen from one possible motion hypothesis. To make the lifted state compatible with the flow action, we use the representation
\[
(\phi(\hat\nu)\cdot s)_t(\nu,g)
:=
s_t(\nu-\hat\nu,\phi_t(\hat\nu)^{-1}g).
\]
The generator-axis shift reflects the change from absolute to relative motion under the transformed input flow. Applying a flow \(\hat\nu\) shifts the state both in space and along the generator axis.

\paragraph{Selective parameter fields.}
We keep Mamba-style input-dependent dynamics, but require them to respect the group action. Let a \(G\)-equivariant parameter generator produce the selective fields
\[
(\Delta_t,B_t,C_t,D_t)=\Gamma(x_t),
\]
where \(\Delta_t(g),B_t(g),C_t(g),D_t(g)\) are evaluated pointwise on \(G\). The discretized SSM parameters are obtained pointwise:
\[
\bar A_t(g)=F_A(\Delta_t(g),A),
\qquad
\bar B_t(g)=F_B(\Delta_t(g),A,B_t(g)).
\]
The selective fields depend only on spatial position and are shared across flow branches. Detailed parameterizations and discretization choices are given in Appendix~\ref{app:disc_and_lifts}.

\subsubsection{Flow-SSM Scan and Equivariance Guarantee}

Combining the lifted input, the lifted state, the transport operator and the shared selective fields gives the Flow-SSM scan:
\[
s_{t+1}(\nu,g)
=
\bar A_t(g)s_t(\nu,\phi_1(\nu)^{-1}g)
+
\bar B_t(g)u_t(\nu,g).
\]
The first term is the transported recurrent memory: the state at \((\nu,g)\) reads from the location that would have moved to \(g\) after one step under generator \(\nu\). The second term injects the current lifted input using the same Mamba-style selective dynamics as in standard SSMs.

The readout is computed pointwise in the lifted space:
\[
y_t(\nu,g)
=
C_t(g)s_t(\nu,g)+D_t(g)u_t(\nu,g).
\]
When an invariant representation is required, lifted output can be pooled over the generator axis \(V\).

\paragraph{Theorem.}
Under \(G\)-equivariant parameter generators and pointwise SSM discretization, the Flow-SSM scan is flow equivariant. In particular, for any \(\hat\nu\in V\),
\[
s_t[\phi(\hat\nu)\cdot x](\nu,g)
=
s_t[x](\nu-\hat\nu,\phi_t(\hat\nu)^{-1}g).
\]
Here, accumulating memory along trajectories $\phi_1(\nu)^{-1}g$ directly yields flow equivariance: in a comoving frame following trajectory $\nu$, spatial transport cancels out the motion, so transforming the input sequence by flow $\hat{\nu}$ simply shifts the accumulated memory intact to the relative trajectory branch $\nu - \hat{\nu}$. The full proof is provided in Appendix~\ref{app:plain_flow_mamba_equivariance}.

\subsection{Hierarchical Flow-SSM}

Flat Flow-SSM aligns recurrent memory with motion over a single product space $V \times G$, representing all motion branches at one fixed spatial resolution. However, real-world motion often exhibits scale-dependent behavior, with distinct dynamical characteristics at the macroscopic and microscopic levels. Modeling such sequences on a single flat resolution cannot simultaneously capture global trajectory structure and fine-grained local evolution. We therefore introduce Hierarchical Flow-SSM as a
coarse-to-fine factorization of Flow-SSM, illustrated in Figure~\ref{fig:method}: the model replaces one flat lifted
state with multiple states defined on different motion and spatial resolutions.

\subsubsection{Quotient Hierarchies and Admissible Scale Pairs}
In multi-scale tracking, coarse spatial grids only need coarse trajectory hypotheses, as fine velocity differences cannot be resolved at low spatial resolution. Group quotients~\cite{cohen2019general,cohen2018spherical} provide a rigorous tool to formalize this resolution matching by quotienting out fine-scale variations. Let \(V^\star\) be the ambient additive generator space and \(G^\star\) the ambient spatial transformation group. We choose subgroup chains
\[
\{0\}=M_0\subset M_1\subset\cdots\subset M_M\subset V^\star,
\qquad
\{e\}=N_0\triangleleft N_1\triangleleft\cdots\triangleleft N_L\triangleleft G^\star,
\]
and define quotient levels
\[
V_m:=V^\star/M_m,\quad \pi_m^V:V^\star\to V_m,
\qquad
G_l:=G^\star/N_l,\quad \pi_l^G:G^\star\to G_l.
\]
Larger \(m\) or \(l\) corresponds to coarser generator or spatial resolution.

Not every generator level \(V_m\) is compatible with every spatial level \(G_l\). Let \(\phi:V^\star\to G^\star\) be the one-step ambient flow map. We call \((m,l)\) \emph{admissible} if
\[
\phi(M_m)\subseteq N_l.
\]
\begin{wrapfigure}{r}{0.48\textwidth}
\centering
\includegraphics[width=0.46\textwidth]{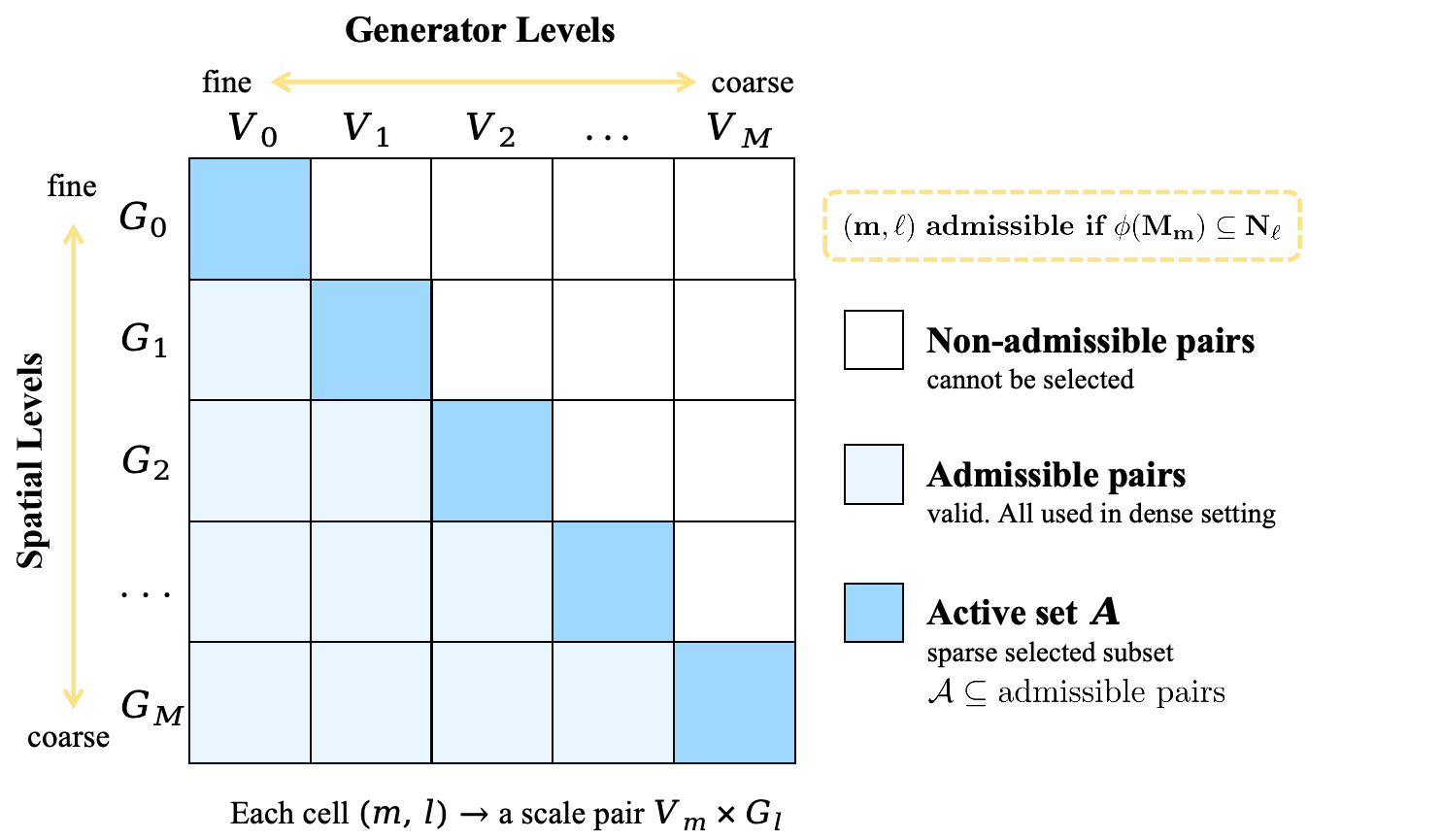}
\caption{\small
Admissible scale pairs.}
\label{fig:admissible_pairs}
\end{wrapfigure}
Intuitively, any fine velocity differences merged into the same coarse velocity bin at level $m$ cause a one-step spatial drift smaller than a single grid cell at level $l$, ensuring that all trajectories within the same bin land in the same spatial location. Such flow descends to a well-defined quotient map
\[
\phi_{m,l}:V_m\to G_l,\qquad
\phi_{m,l}(\pi_m^V(v)):=\pi_l^G(\phi(v)).
\]

As a simple example, consider 2D translations on a \(32\times32\) periodic grid.
Let \(G_0,G_1,G_2\) be spatial grids of size \(32\times32\), \(16\times16\), and
\(8\times8\), respectively. Let \(V_0,V_1,V_2\) be velocity levels at matching
resolutions: \(V_0\) keeps pixel-level velocities, \(V_1\) groups velocities into
\(2\)-pixel bins, and \(V_2\) groups them into \(4\)-pixel bins. A pair
\((V_m,G_l)\) is admissible if the velocity differences discarded by \(V_m\) cannot be resolved at spatial level \(G_l\). In this example, admissibility is simply
\(m\le l\) in Figure~\ref{fig:admissible_pairs}.
Thus, coarse velocity bins can only be used on sufficiently coarse spatial grids.
We choose the active set \(\mathcal A\) as a subset of all admissible pairs.
A dense \(\mathcal A\) approaches the full admissible hierarchy, while in practice we often use a sparse near-diagonal choice.

\subsubsection{Levelwise Flow-SSM Updates}

For each pair \((m,l)\in\mathcal A\), Hierarchical Flow-SSM maintains a lifted state on its own quotient generator and spatial spaces:
\[
s_t^{m,l}\in \mathcal F(V_m\times G_l;\mathbb R^{N_{m,l}}).
\]
Since admissibility gives a well-defined quotient flow \(\phi_{m,l}:V_m\to G_l\), the Flow-SSM update from Section~2.2.2 can be applied directly and independently at each level:
\[
s_{t+1}^{m,l}(v,g)
=
\bar A_t^l(g)s_t^{m,l}(v,\phi_{m,l}(v)^{-1}g)
+
\bar B_t^l(g)u_t^{m,l}(v,g).
\]
Here the selective fields are generated from the spatial feature \(x_t^{(l)}\) at level \(G_l\), and are shared across \(V_m\). Coarse levels capture global transport with fewer states, while fine levels refine local details at higher resolution.

\subsubsection{Equivariant Cross-Scale Communication}

Once multiple levels are introduced, states could communicate across scales. However, passing messages across scales cannot be an arbitrary mapping: it must keep moving reference frames aligned between levels, routing memory from a source trajectory and spatial cell only to compatible trajectories and locations at the target scale. Formally, for a cross-scale communication \(\alpha\to\beta\) from \(\alpha=(p,q)\) to \(\beta=(m,l)\), let
\[
K_{\alpha\to\beta}:
\mathcal F(V_p\times G_q;\mathbb R^{N_\alpha})
\to
\mathcal F(V_m\times G_l;\mathbb R^{N_\beta})
\]
be the communicator. To preserve trajectory alignment under motion shifts, we require \(K_{\alpha\to\beta}\) to act as an intertwiner~\cite{cohen2019general}:
\[
K_{\alpha\to\beta} T_\alpha^t(\hat v)
=
T_\beta^t(\hat v) K_{\alpha\to\beta},
\]
where \(T_\alpha^t(\hat v)\) and \(T_\beta^t(\hat v)\) are the induced flow actions on the source and target levels. In words, communicating after applying a flow should give the same result as applying the corresponding flow after communication. The total message received by
level \((m,l)\) is
\[
\eta_t^{m,l}
=
\sum_{\alpha:\alpha\to(m,l)}
K_{\alpha\to(m,l)} s_t^\alpha .
\]
We give the exact quotient-space definition of \(T_\alpha^t\), the quotient
broadcast formula, and the formal proof in Appendix~\ref{app:exact_quotient_pullback_communicator}.

\subsubsection{Hierarchical Flow-SSM}

We now put the quotient hierarchy, levelwise Flow-SSM updates, and equivariant cross-scale messages together. Each active level updates its transported recurrent state, receives messages from connected levels, computes a levelwise readout, and contributes to the final multi-scale output. The full procedure is summarized in Algorithm~\ref{alg:static-hier-flow-SSM}.

\begin{algorithm}[t]
\caption{Hierarchical Flow-SSM}
\label{alg:static-hier-flow-SSM}
\begin{algorithmic}[1]
\Require sequence \(\{x_t\}_{t=0}^{T-1}\) on \(G^\star\), active set \(\mathcal A\), edge set \(\mathcal E\), quotient flows \(\phi_{m,l}\)
\State initialize \(s_0^{m,l}(v,g)\leftarrow 0\) for all \((m,l)\in\mathcal A\)
\For{\(t=0,\ldots,T-1\)}
    \For{each spatial level \(l\)}
        \State compute \(G_l\)-equivariant fields \((\Delta_t^l,B_t^l,C_t^l,D_t^l)\)
        \State discretize pointwise to obtain \(\bar A_t^l,\bar B_t^l\)
    \EndFor
    \For{each active pair \((m,l)\in\mathcal A\)}
        \State form lifted input \(u_t^{m,l}(v,g)\)
        \State compute cross-scale message
        \Statex \hspace{\algorithmicindent}
        \(\displaystyle
        \eta_t^{m,l}
        =
        \sum_{(p,q):(p,q)\to(m,l)\in\mathcal E}
        K_{(p,q)\to(m,l)}s_t^{p,q}
        \)
        \State update transported recurrent state
        \Statex \hspace{\algorithmicindent}
        \(\displaystyle
        s_{t+1}^{m,l}(v,g)
        =
        \bar A_t^l(g)s_t^{m,l}\!\left(v,\phi_{m,l}(v)^{-1}g\right)
        +
        \bar B_t^l(g)u_t^{m,l}(v,g)
        +
        \eta_t^{m,l}(v,g)
        \)
        \State compute levelwise output \(y_t^{m,l}\)
    \EndFor
    \State fuse levelwise outputs to obtain \(y_t^{\mathrm{multi}}\)
\EndFor
\State \Return \(\{y_t^{\mathrm{multi}}\}_{t=0}^{T-1}\)
\end{algorithmic}
\end{algorithm}

\paragraph{Theorem.}
Suppose all active scale pairs are admissible and all cross-scale communicators are intertwiners. Then the Hierarchical Flow-SSM is flow equivariant. In particular, for each active level \((m,l)\),
\[
s_t^{m,l}[\phi(\hat v)\cdot x](v,g)
=
s_t^{m,l}[x]\left(
v-\pi_m^V(\hat v),
\phi_{m,l,t}(\pi_m^V(\hat v))^{-1}g
\right).
\]
In other words, an input motion \(\hat v\) induces a synchronized shift across the entire hierarchy, where each level \((m,l)\) tracks the trajectory at its own velocity and spatial granularity via \(\pi_m^V(\hat v)\) and \(\phi_{m,l,t}(\pi_m^V(\hat v))\). The proof is given in
Appendix~\ref{app:hierarchical_communication_equivariance}
and Appendix~\ref{app:exact_quotient_pullback_communicator}.

\section{Experiment}
\label{sec:exp}

\subsection{Controlled validation on Moving and Rotating MNIST}

\paragraph{Task overview.}
We use Moving and Rotating MNIST as controlled prediction benchmarks~\cite{srivastava2015unsupervised,keller2025fernn}. In both datasets, each sequence is constructed by compositing two MNIST digits on a shared canvas and evolving them under constant-velocity motion. For Moving MNIST, each digit follows a constant 2D translation with velocity sampled from
\begin{equation}
    \{-2,-1,0,1,2\}\times\{-2,-1,0,1,2\}.
\end{equation}
For Rotating MNIST, each digit rotates with a constant angular velocity sampled from
\begin{equation}
    \{-40,-20,0,20,40\}
\end{equation}
degrees per frame. We consider two direct forecasting protocols: given 10 frames, predict 10 future frames, and given 10 frames, predict 50 future frames. The first setting is trained and evaluated on 20-frame sequences, while the second is trained on 60-frame sequences for 10-to-50 prediction.

\begin{figure}[H]
    \centering
    
    \includegraphics[width=0.75\linewidth]{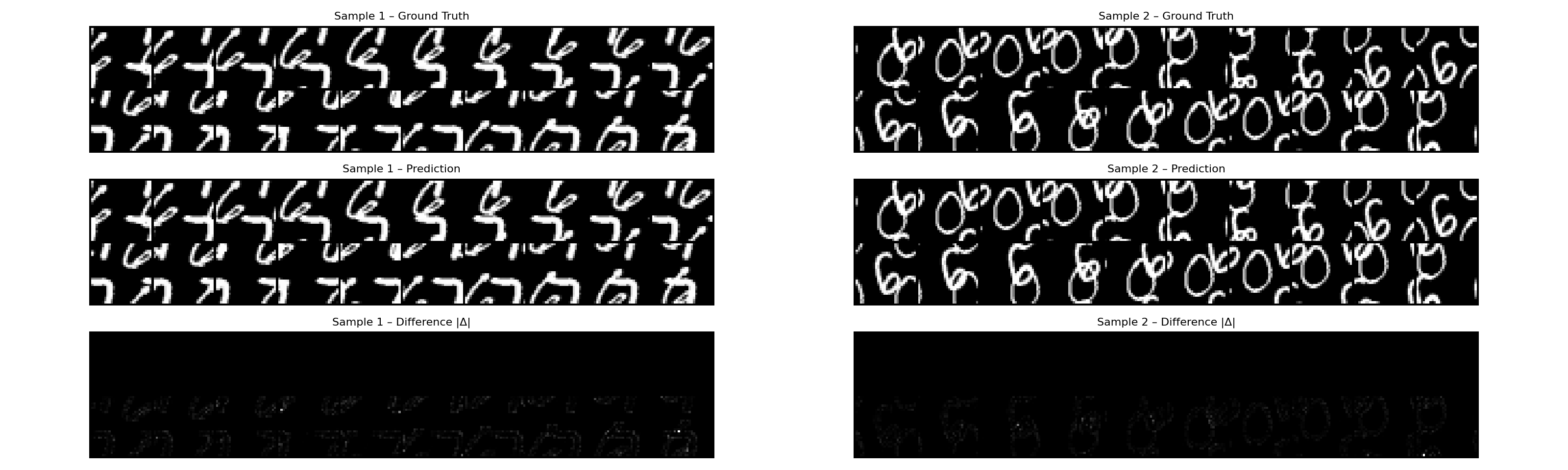}
    \caption{Qualitative prediction examples on Moving MNIST. The first row shows the ground-truth future sequence, the second row shows the model prediction, and the third row visualizes the absolute error. The consistently small error maps indicate that the predicted frames closely follow the ground-truth.}
    \label{fig:mnist_samples}
\end{figure}

\paragraph{Results.}
Table~\ref{tab:mnist_results} shows that Flow-SSM achieves very low prediction error on both Moving and Rotating MNIST. In the 10-to-10 setting, it matches or improves upon FERNN, indicating that the flow-aligned selective scan behaves accurately when the motion structure is explicit. It also remains accurate in the 10-to-50 setting, showing that the model can stably capture longer consistent motion trajectories, as illustrated qualitatively in Figure~\ref{fig:mnist_samples}.

\begin{table}
\centering
\caption{MNIST prediction results. Lower test MSE is better.}
\label{tab:mnist_results}
\begin{subtable}{0.47\linewidth}
\centering
\caption{Moving MNIST}
\begin{tabular}{lc}
\toprule
Experiment & Test MSE $\downarrow$ \\
\midrule
FERNN, $10\to10$ & $1.1\times10^{-4}$ \\
FERNN, $10\to50$ & $2.7\times10^{-4}$ \\
Flow-SSM, $10\to10$ & \textbf{$6.3\times10^{-5}$} \\
Flow-SSM, $10\to50$ & \textbf{$1.5\times10^{-4}$} \\
\bottomrule
\end{tabular}
\end{subtable}
\hfill
\begin{subtable}{0.47\linewidth}
\centering
\caption{Rotating MNIST}
\begin{tabular}{lc}
\toprule
Experiment & Test MSE $\downarrow$ \\
\midrule
FERNN, $10\to10$ & $6.1\times10^{-4}$ \\
FERNN, $10\to50$ & $9.4\times10^{-4}$ \\
Flow-SSM, $10\to10$ & \textbf{$2.4\times10^{-4}$} \\
Flow-SSM, $10\to50$ & \textbf{$4.7\times10^{-4}$} \\
\bottomrule
\end{tabular}
\end{subtable}
\end{table}

\subsection{KTH action recognition under induced motion}

\begin{figure}
    \centering
    \includegraphics[width=0.65\linewidth]{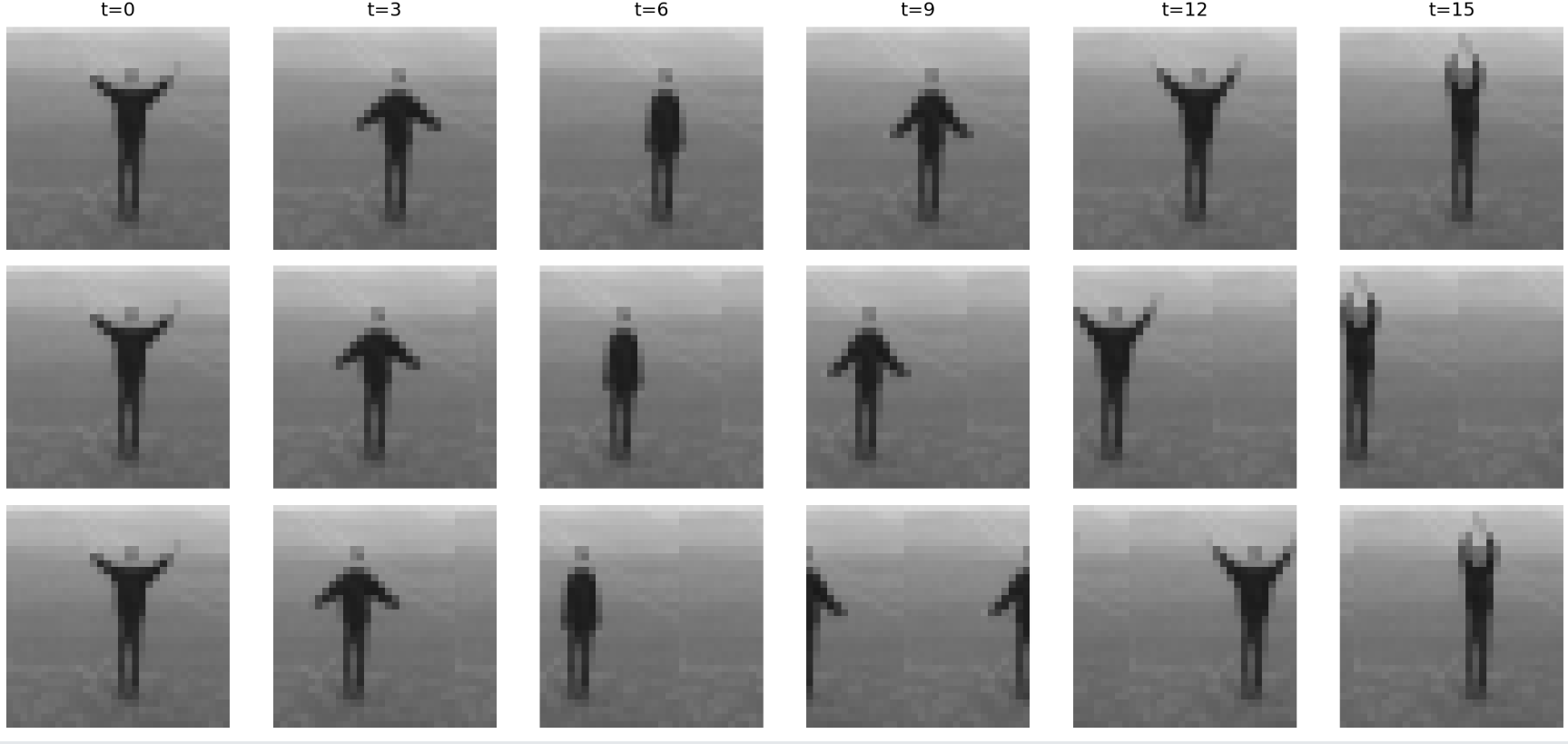}
    \caption{KTH action clips under induced translation. Rows correspond to induced horizontal velocities \(v_x=0\), \(v_x=1\), and \(v_x=2\), while columns correspond to time steps \(t=0,3,6,9,12,15\).}
    \label{fig:kth_motion}
\end{figure}

\paragraph{Task overview.}
We use KTH action recognition~\cite{schuldt2004recognizing} under induced motion as an intermediate benchmark between controlled synthetic sequences and more complex real-world spatiotemporal data. The benchmark is built from KTH videos of 25 subjects performing 6 action classes. On top of the original action content, we impose additional translation flows on each clip to simulate camera motion. We consider two motion settings:
\begin{equation}
    V_{1}=\{-1,0,1\}\times\{-1,0,1\},
    \qquad
    V_{2}=\{-2,-1,0,1,2\}\times\{-2,-1,0,1,2\}.
\end{equation}
Example clips under induced translation are shown in Figure~\ref{fig:kth_motion}.
We compare plain Mamba, FERNN, and Flow-SSM under the same classification protocol. In addition to accuracy, we analyze internal branch behavior to test whether the model uses flow-aligned reference frames in a motion-consistent way.

\paragraph{Main classification results.}
Table~\ref{tab:kth_main_accuracy} reports the main classification accuracy under induced motion. Here \(V_i\to V_j\) denotes training on clips augmented with induced translation
velocities from \(V_i\) and testing on clips augmented with velocities from \(V_j\),
therefore \(V_1\to V_2\) evaluates generalization to a broader test-time motion
range, while \(V_2\to V_2\) is the matched-motion setting.
Flow-SSM substantially outperforms both FERNN and plain Mamba in both cases.

\begin{table}[H]
\centering
\caption{KTH action recognition under induced motion. Higher classification accuracy is better.}
\label{tab:kth_main_accuracy}
\vspace{8pt}
\begin{tabular}{lccc}
\toprule
Model & Parameters & \(V_1\to V_2\) & \(V_2\to V_2\) \\
\midrule
Mamba & 0.53M & 0.477 & 0.497 \\
FERNN & 0.54M & 0.540 & 0.571 \\
Flow-SSM & 0.53M & \textbf{0.697} & \textbf{0.729} \\
\bottomrule
\end{tabular}
\end{table}

\paragraph{Internal flow mechanism analysis}

Classification accuracy alone does not show whether the model organizes its
flow branches in a meaningful way. We therefore evaluate representative
checkpoints with branch-level diagnostics. The definition of reported metrics in Table~\ref{tab:kth_mechanism} are in the appendix.

\begin{table}[ht]
\centering
\small
\setlength{\tabcolsep}{4.5pt}
\caption{Representative KTH branch-level mechanism analysis. Higher is better for all metrics.}
\label{tab:kth_mechanism}
\vspace{8pt}
\begin{tabular}{llccc}
\toprule
Model & Setting & Hit@1 $\uparrow$ & Top-5 $\uparrow$ & Drop-GT Acc. $\uparrow$ \\
\midrule
FERNN & \(V_1\to V_2\) & 0.299 & 0.882 & 0.137 \\
Flow-SSM & \(V_1\to V_2\) & \textbf{0.308} & \textbf{0.944} & \textbf{0.379} \\
\midrule
FERNN & \(V_2\to V_2\) & 0.183 & 0.562 & 0.204 \\
Flow-SSM & \(V_2\to V_2\) & \textbf{0.320} & \textbf{0.961} & \textbf{0.520} \\
\bottomrule
\end{tabular}
\end{table}

The mechanism analysis suggests that Flow-SSM develops a more structured and
robust use of its velocity branches. In both \(V_1\to V_2\) and \(V_2\to V_2\),
the flow-consistent branch is more frequently ranked among the high-importance
branches, indicating better alignment between the model and the ground truth. At the same time, Flow-SSM maintains higher
accuracy after the ground-truth branch is removed. This suggests that predictive information is distributed across nearby flow branches rather than concentrated in a single velocity hypothesis.

\subsection{Natural-video prediction on UCF-101}

\textbf{Task overview.}
We further evaluate Flow-SSM on self-supervised video prediction using UCF-101~\cite{soomro2012ucf101}. Unlike the controlled motion in MNIST or the induced translations in KTH, natural videos contain camera motion, nonrigid human motion, and spatially heterogeneous dynamics that are not constrained to our discrete velocity branches. We observe 8 frames and predict the next 4, comparing Mamba, FERNN, and Flow-SSM under comparable computational budgets. We additionally evaluate a high-motion subset to examine robustness under more pronounced motion.

\begin{table}[H]
\centering
\small
\setlength{\tabcolsep}{4pt}
\caption{UCF-101 video prediction results. Higher PSNR and SSIM indicate better prediction quality.}
\label{tab:ucf101_main}
\vspace{8pt}
\begin{tabular}{lcccc}
\toprule
Model
& PSNR$\uparrow$
& SSIM$\uparrow$
& \shortstack{High-motion\\PSNR$\uparrow$}
& \shortstack{High-motion\\SSIM$\uparrow$} \\
\midrule
Mamba
& 19.874 & 0.679 & 17.416 & 0.554 \\
FERNN
& 19.738 & 0.673 & 17.278 & 0.556 \\
Flow-SSM
& \textbf{21.064}
& \textbf{0.717}
& \textbf{19.106}
& \textbf{0.644} \\
\bottomrule
\end{tabular}
\end{table}

\textbf{Results.}
Table~\ref{tab:ucf101_main} shows that Flow-SSM outperforms both Mamba and FERNN on natural-video prediction. Compared with Mamba, Flow-SSM improves overall PSNR by 1.190 dB, with a larger gain of 1.690 dB on the high-motion subset. The corresponding SSIM improvements further support this advantage. These results suggest that trajectory-aligned recurrence remains effective under complex, nonrigid motion, even when the underlying trajectories do not exactly match the predefined velocity branches.

\subsection{SEVIR weather nowcasting}

\paragraph{Task overview.}
We use SEVIR~\cite{veillette2020sevir} as a realistic large-scale nowcasting benchmark~\cite{shi2015convolutional} beyond controlled motion datasets. SEVIR is a storm event dataset for short-term weather forecasting, and we focus on its VIL modality, which represents vertically integrated liquid water content from radar observations. In this task, a model observes past VIL radar frames and predicts future frames. 
We compare four models under the same forecasting protocol: Mamba, FERNN, Flow-SSM, and Hierarchical Flow-SSM. We report threshold-based nowcasting scores, including CSI74 and CSI133, which evaluate precipitation prediction at two intensity levels. Detailed data preprocessing, input-output configurations, and training settings are provided in the appendix.

\paragraph{Main forecasting results.}
We train all models under the \(8\to8\) protocol, where \(a\to b\) means observing
\(a\) past VIL frames and predicting the next \(b\) frames. Table~\ref{tab:sevir_main}
reports both the matched \(8\to8\) setting and a longer \(12\to12\) evaluation.
We use CSI74 and CSI133 as threshold-based precipitation scores.

\begin{table}[H]
\centering
\footnotesize
\setlength{\tabcolsep}{3pt}
\caption{SEVIR VIL nowcasting results. CSI74 and CSI133 are threshold-based precipitation scores; higher is better. Results are mean $\pm$ sample standard deviation over five independent seeds, except for the single-run Mamba baseline.}
\label{tab:sevir_main}
\vspace{8pt}
\begin{tabular}{lccccc}
\toprule
Model & Parameters
& \shortstack{\(8\to8\)\\CSI74}
& \shortstack{\(8\to8\)\\CSI133}
& \shortstack{\(12\to12\)\\CSI74}
& \shortstack{\(12\to12\)\\CSI133} \\
\midrule
Mamba & 1.221M
& 0.597 & 0.226 & 0.540 & 0.160 \\
FERNN & 1.700M
& \(0.640\pm0.007\)
& \(0.258\pm0.006\)
& \(0.582\pm0.005\)
& \(0.173\pm0.005\) \\
Flow-SSM & 1.333M
& \(0.638\pm0.006\)
& \(0.251\pm0.008\)
& \(0.581\pm0.006\)
& \(0.172\pm0.010\) \\
Hier Flow-SSM & 1.340M
& \(\mathbf{0.652}\pm0.004\)
& \(\mathbf{0.264}\pm0.005\)
& \(\mathbf{0.591}\pm0.008\)
& \(\mathbf{0.180}\pm0.009\) \\
\bottomrule
\end{tabular}
\end{table}

All the flow-aware models consistently outperform plain Mamba, showing that motion-aligned
recurrence improves forecasting performance on realistic radar sequences. Hier Flow-SSM gives the
best scores across all reported settings with nearly the same parameter count as
Flow-SSM. Its gain on CSI133 suggests that hierarchy helps combine coarse storm
motion with local high-intensity precipitation structure; additional cross-scale
probes are provided in Appendix~\ref{app:exp_detail}.

\section{Discussion}
\label{sec:discussion}

\paragraph{Limitations and Future Work.}
Hierarchical Flow-SSM may benefit spatiotemporal forecasting and video understanding through motion-consistent sequence modeling. However, deployment in safety-critical settings still requires calibration, uncertainty awareness, and human oversight, since prediction errors may affect downstream decisions. The model has several limitations: the exact formulation relies on a discrete set of constant-velocity flow generators \(V\). This shift representation makes memory and computation scale with the size of the generator set, and truncating \(V\) to a finite set can introduce boundary equivariance errors for motions outside the represented range. A natural future direction is to reduce the large generator sets through
frequency-domain structure. Since the comoving formulation turns flow
transformations into shifts along the generator axis, Fourier or band-limited
representations of \(V\) could provide a multi-resolution compression of motion
hypotheses while preserving a structured description of the flow action. Finally, real physical systems may involve acceleration, deformation, splitting and merging structures, or other non-autonomous dynamics beyond the constant or locally persistent motions studied here. Future work should explore continuous or steerable flow generators~\cite{hasani2022liquid,azari2022equivariant}, principled dynamic routing with controllable approximate-equivariance error, and sparse tensor or custom CUDA implementations that preserve the hardware efficiency of state space models.

\paragraph{Related Work.}
Our work sits at the intersection of state space sequence models, dynamic equivariance, and geometric deep learning. State space models \cite{gu2020hippo, gu2022s4, smith2023s5}, and particularly Mamba \cite{gu2023mamba,dao2024mamba2}, have revolutionized sequence modeling through input-dependent selective scans and hardware-efficient linear-time complexity. However, by processing sequences in a flat, single-scale manner, they accumulate disconnected traces at fixed spatial coordinates rather than tracking moving entities, leaving them structurally unaware of the geometric and dynamic symmetries underlying physical data \cite{jaderberg2015spatial, zhang2022translation, wang2021incorporating}. Recently, FERNNs \cite{keller2025fernn} addressed this by introducing a formal framework for time-parameterized symmetries, demonstrating that lifting hidden states to explicitly moving reference frames allows models to track continuous flows safely. Yet, FERNNs operate exclusively on a single spatial and velocity scale, fundamentally missing the hierarchical organization of natural dynamics where local interactions form macroscopic structures. Other efforts to incorporate continuous time or motion symmetries \cite{zhu2019motion, keller2022topographic, keller2023neural} typically face similar structural bottlenecks. In parallel, geometric deep learning has explored multiscale equivariance through various mechanisms: hierarchical graph networks utilizing E(n)-equivariant pooling \cite{han2022equivariant}, steerable filters on arbitrary continuous Lie groups \cite{finzi2020generalizing, romero2020attentive, cesa2022program, zhdanov2024clifford, diaconu2019learning}, hierarchical representations in hyperbolic spaces via Cartan networks \cite{milanesio2025cartan}, and equivariant normalizing flows \cite{satorras2021en, bogatskiy2020lorentz, mahony2022observer}. While powerful, these models predominantly focus on static spatial transformations rather than temporal flows. Hierarchical Flow-SSM extends flow-equivariant recurrent modeling to selective state-space architectures with hierarchical transport. By formalizing a multiscale framework that supports exact cross-scale communication under continuous flow transformations, we endow modern state space models with both dynamic flow equivariance and explicit structural hierarchy.

\section*{Acknowledgments}

This work was supported by the National Natural Science
Foundation of China (Grant No. 62676211).

\bibliographystyle{unsrt}
\bibliography{ref}

\clearpage

\clearpage
\appendix

\section*{Appendix Contents}
\startcontents[appendix]
\printcontents[appendix]{l}{1}{\setcounter{tocdepth}{3}}

\clearpage

\section{Additional Method Details and Equivariance Proofs}
\label{app:additional_method_details}

This appendix provides additional details omitted from the main method section. We first specify the selective state-space discretization and the input-lift variants used by Flow-SSM. We then prove the flow equivariance of plain Flow-SSM in left-comoving coordinates, and finally prove that the static hierarchical communication preserves equivariance when each cross-scale communicator is an intertwiner.

\subsection{Selective Discretization and Input Lifts}
\label{app:disc_and_lifts}

\paragraph{Selective fields.}
Let \(G\) be the spatial group and let \(x_t\in \mathcal F(G;\mathbb R^C)\) be the input frame at time \(t\). At each spatial location \(g\in G\), the selective fields are generated by \(G\)-equivariant maps:
\begin{align}
    \Delta_t(g) &= \operatorname{softplus}\bigl(\Phi_\Delta(x_t)(g)\bigr), \\
    B_t(g) &= \Phi_B(x_t)(g), \\
    C_t(g) &= \Phi_C(x_t)(g), \\
    D_t(g) &= \Phi_D(x_t)(g).
\end{align}
Here \(\Delta_t(g)>0\) is the step size used to discretize the continuous state-space dynamics, while \(B_t(g),C_t(g),D_t(g)\) are the input, readout, and skip coefficients.

\paragraph{Pointwise selective SSM discretization.}
Let \(A\in\mathbb R^{N\times N}\) be the continuous-time state matrix~\cite{gu2021lssl,gu2022s4,smith2023s5} shared over space and time. In the diagonal Mamba-style parameterization, \(A\) is usually taken to be diagonal or channel-wise, with stable entries. At each spatial location \(g\), we discretize the continuous-time system
\begin{equation}
    \frac{d s(\tau)}{d\tau}=A s(\tau)+B_t(g)u(\tau)
\end{equation}
with a zero-order hold over an interval of length \(\Delta_t(g)\). This gives
\begin{align}
    \bar A_t(g)
    &=
    F_A\bigl(\Delta_t(g),A\bigr)
    :=
    \exp\bigl(\Delta_t(g)A\bigr),
    \label{eq:appendix_Abar_discretization}
    \\
    \bar B_t(g)
    &=
    F_B\bigl(\Delta_t(g),A,B_t(g)\bigr)
    :=
    \int_0^{\Delta_t(g)}
    \exp\bigl((\Delta_t(g)-\tau)A\bigr)\,d\tau\, B_t(g).
    \label{eq:appendix_Bbar_discretization}
\end{align}
When \(A\) is invertible, the second expression can be written as
\begin{equation}
    \bar B_t(g)
    =
    A^{-1}\bigl(\exp(\Delta_t(g)A)-I\bigr)B_t(g).
\end{equation}
For diagonal \(A=\operatorname{diag}(a_1,\ldots,a_N)\), this becomes the elementwise formula
\begin{align}
    \bar A_{t,i}(g) &= \exp\bigl(\Delta_t(g)a_i\bigr), \\
    \bar B_{t,i}(g) &=
    \begin{cases}
    \displaystyle
    \frac{\exp(\Delta_t(g)a_i)-1}{a_i}B_{t,i}(g), & a_i\neq 0,\\[1.1em]
    \Delta_t(g)B_{t,i}(g), & a_i=0.
    \end{cases}
\end{align}
In the main text we write this compactly as
\begin{equation}
    \bar A_t(g)=F_A(\Delta_t(g),A),
    \qquad
    \bar B_t(g)=F_B(\Delta_t(g),A,B_t(g)).
\end{equation}
The equivariance proofs below only require that \(F_A\) and \(F_B\) are applied pointwise in \(g\). Therefore the proof is unchanged for stabilized diagonal implementations or other pointwise selective-scan discretizations~\cite{gu2023mamba,dao2024mamba2}.

\paragraph{Trivial input lift.}
The simplest input lift~\cite{cohen2018spherical,bekkers2018roto,cohen2019general} copies the same spatial feature to every generator channel:
\begin{equation}
    u_t[x](v,g)
    :=
    \Phi_{\mathrm{in}}(x_t)(g),
    \qquad v\in V,\\ g\in G.
    \label{eq:appendix_trivial_lift}
\end{equation}
This is the safest exact lift: it does not introduce generator-dependent spatial mixing before the recurrent scan.

\paragraph{Non-trivial spatial input lift.}
A richer input lift can mix nearby spatial positions while preserving equivariance. Let \(\mathcal N_G\subset G\) be a finite local support set, and let \(U_a\) be learned channel matrices for \(a\in\mathcal N_G\). Define
\begin{equation}
    u_t[x](v,g)
    :=
    \sum_{a\in\mathcal N_G}
    U_a\,\Phi_{\mathrm{in}}(x_t)(g a).
    \label{eq:appendix_nontrivial_spatial_lift}
\end{equation}
The right multiplication by \(a\) means that the same local stencil is used at every spatial location. Hence this is a group-convolutional input lift and is equivariant under the left action of \(G\). For image translations, Eq.~\eqref{eq:appendix_nontrivial_spatial_lift} reduces to an ordinary local convolutional lift.

\paragraph{Flow-aligned temporal input lift.}
The input lift may also mix previous frames after aligning them according to the candidate flow generator. A flow-aligned FIR lift is
\begin{equation}
    u_t[x](v,g)
    :=
    \sum_{k=0}^{K-1}\sum_{a\in\mathcal N_G}
    U_{k,a}\,
    \Phi_{\mathrm{in}}(x_{t-k})
    \bigl(\psi_k(v)^{-1}g a\bigr).
    \label{eq:appendix_fir_lift}
\end{equation}
This lift first transports the past frame \(x_{t-k}\) by \(\psi_k(v)^{-1}\), thereby placing it in the reference frame associated with generator \(v\), and then applies a fixed local spatial stencil. Eq.~\eqref{eq:appendix_trivial_lift} is recovered from Eq.~\eqref{eq:appendix_fir_lift} by taking \(K=1\) and \(\mathcal N_G=\{e\}\).

\subsection{Flow Equivariance of Plain Flow-SSM}
\label{app:plain_flow_mamba_equivariance}

\paragraph{Spatial action and flow action.}
Let \(G\) be the spatial group. We use the standard left action~\cite{cohen2019general,bronstein2021gdl} of \(G\) on signals \(x\in\mathcal F(G;\mathbb R^C)\):
\begin{equation}
    (\gamma\cdot x)(g):=x(\gamma^{-1}g),
    \qquad \gamma,g\in G.
\end{equation}
Let \(V\) be the generator set, and let \(\psi_t(v)\in G\) be the time-\(t\) flow element generated by \(v\in V\). For a fixed input-flow generator \(\hat v\in V\), define
\begin{equation}
    (\mathcal T_{\hat v}x)_t(g)
    :=
    x_t\bigl(\psi_t(\hat v)^{-1}g\bigr).
    \label{eq:appendix_input_flow_action}
\end{equation}
Thus frame \(t\) is transformed by the time-dependent group element \(\psi_t(\hat v)\).

\paragraph{Plain Flow-SSM recurrence.}
The lifted state is
\begin{equation}
    s_t[x]\in\mathcal F(V\times G;\mathbb R^N),
    \qquad
    s_t[x](v,g)\in\mathbb R^N.
\end{equation}
We use the convention that \(s_t\) is the state after processing frame \(x_t\). The transition is
\begin{equation}
    s_t[x](v,g)
    =
    \bar A_t[x](g)
    s_{t-1}[x]\bigl(v,\psi_1(v)^{-1}g\bigr)
    +
    \bar B_t[x](g)u_t[x](v,g).
    \label{eq:appendix_plain_scan}
\end{equation}
The readout is
\begin{equation}
    y_t[x](v,g)
    =
    C_t[x](g)s_t[x](v,g)
    +
    D_t[x](g)u_t[x](v,g).
    \label{eq:appendix_plain_readout}
\end{equation}

\paragraph{Conditions.}
The following conditions are satisfied by the additive flow setting used in our model.
First, the generator set is closed under relative shifts:
\begin{equation}
    v-\hat v\in V,
    \qquad \forall v,\hat v\in V.
    \label{eq:appendix_V_closed}
\end{equation}
Second, for each fixed generator \(v\), the flow satisfies the same-generator composition law
\begin{equation}
    \psi_0(v)=e,
    \qquad
    \psi_a(v)\psi_b(v)=\psi_{a+b}(v).
    \label{eq:appendix_same_generator_composition}
\end{equation}
In particular,
\begin{equation}
    \psi_1(v)^{-1}\psi_t(v)=\psi_{t-1}(v).
    \label{eq:appendix_transport_identity}
\end{equation}
Third, the flow family satisfies the relative-flow identity
\begin{equation}
    \psi_t(\hat v)^{-1}\psi_t(v)=\psi_t(v-\hat v).
    \label{eq:appendix_relative_flow_identity}
\end{equation}
For translation flows, this is simply the statement that removing a background velocity \(\hat v\) from \(v\) gives the relative velocity \(v-\hat v\).

Fourth, the selective parameter generators are \(G\)-equivariant. For any generator
\(\Phi\in\{\Phi_\Delta,\Phi_B,\Phi_C,\Phi_D,\Phi_{\mathrm{in}}\}\),
\begin{equation}
    \Phi[\gamma\cdot z](g)=\Phi[z](\gamma^{-1}g).
    \label{eq:appendix_phi_equivariant}
\end{equation}
Since the SSM discretization is pointwise in \(g\), the discretized coefficients inherit the same covariance:
\begin{align}
    \bar A_t[\mathcal T_{\hat v}x](g)
    &=
    \bar A_t[x]\bigl(\psi_t(\hat v)^{-1}g\bigr), \\
    \bar B_t[\mathcal T_{\hat v}x](g)
    &=
    \bar B_t[x]\bigl(\psi_t(\hat v)^{-1}g\bigr),
    \label{eq:appendix_Abar_Bbar_covariance}
\end{align}
and similarly for \(C_t\) and \(D_t\). Finally, the initial state is equivariant; in the standard case we use zero initialization.

\subsubsection{Left-comoving coordinates}

The direct proof in the original coordinates \((v,g)\) is cumbersome because Eq.~\eqref{eq:appendix_plain_scan} contains the transported recurrent lookup
\(s_{t-1}(v,\psi_1(v)^{-1}g)\). We remove this transport by defining the left-comoving state
\begin{equation}
    r_t[x](v,h)
    :=
    s_t[x]\bigl(v,\psi_t(v)h\bigr).
    \label{eq:appendix_left_comoving_state}
\end{equation}
Equivalently,
\begin{equation}
    s_t[x](v,g)
    =
    r_t[x]\bigl(v,\psi_t(v)^{-1}g\bigr).
    \label{eq:appendix_inverse_left_comoving_state}
\end{equation}
The coordinate \(h\) is the spatial coordinate in the reference frame moving with generator \(v\).

Substituting \(g=\psi_t(v)h\) into Eq.~\eqref{eq:appendix_plain_scan}, we get
\begin{align}
    r_t[x](v,h)
    &=
    \bar A_t[x]\bigl(\psi_t(v)h\bigr)
    s_{t-1}[x]\bigl(v,\psi_1(v)^{-1}\psi_t(v)h\bigr) \\
    &\quad+
    \bar B_t[x]\bigl(\psi_t(v)h\bigr)
    u_t[x]\bigl(v,\psi_t(v)h\bigr).
\end{align}
Using Eq.~\eqref{eq:appendix_transport_identity},
\begin{equation}
    s_{t-1}[x]\bigl(v,\psi_1(v)^{-1}\psi_t(v)h\bigr)
    =
    s_{t-1}[x]\bigl(v,\psi_{t-1}(v)h\bigr)
    =
    r_{t-1}[x](v,h).
\end{equation}
Define
\begin{align}
    \widetilde A_t[x](v,h)
    &:=
    \bar A_t[x]\bigl(\psi_t(v)h\bigr), \\
    \widetilde B_t[x](v,h)
    &:=
    \bar B_t[x]\bigl(\psi_t(v)h\bigr), \\
    \widetilde u_t[x](v,h)
    &:=
    u_t[x]\bigl(v,\psi_t(v)h\bigr).
\end{align}
Then the recurrence becomes pointwise in \((v,h)\):
\begin{equation}
    r_t[x](v,h)
    =
    \widetilde A_t[x](v,h)r_{t-1}[x](v,h)
    +
    \widetilde B_t[x](v,h)\widetilde u_t[x](v,h).
    \label{eq:appendix_comoving_recurrence}
\end{equation}
This is the key simplification. It uses only the natural same-generator flow composition identity and does not require any commutation between \(h\) and \(\psi_t(v)\).

\subsubsection{Covariance of coefficients and input lifts}

We first show that the comoving coefficients transform by a shift on the generator axis. For \(\widetilde A_t\),
\begin{align}
    \widetilde A_t[\mathcal T_{\hat v}x](v,h)
    &=
    \bar A_t[\mathcal T_{\hat v}x]\bigl(\psi_t(v)h\bigr) \\
    &=
    \bar A_t[x]\bigl(\psi_t(\hat v)^{-1}\psi_t(v)h\bigr) \\
    &=
    \bar A_t[x]\bigl(\psi_t(v-\hat v)h\bigr) \\
    &=
    \widetilde A_t[x](v-\hat v,h),
    \label{eq:appendix_Atilde_covariance}
\end{align}
where we used Eq.~\eqref{eq:appendix_relative_flow_identity}. The same argument gives
\begin{align}
    \widetilde B_t[\mathcal T_{\hat v}x](v,h)
    &=
    \widetilde B_t[x](v-\hat v,h), \\
    \widetilde C_t[\mathcal T_{\hat v}x](v,h)
    &=
    \widetilde C_t[x](v-\hat v,h), \\
    \widetilde D_t[\mathcal T_{\hat v}x](v,h)
    &=
    \widetilde D_t[x](v-\hat v,h).
    \label{eq:appendix_other_coeff_covariance}
\end{align}

For the trivial input lift in Eq.~\eqref{eq:appendix_trivial_lift},
\begin{align}
    \widetilde u_t[\mathcal T_{\hat v}x](v,h)
    &=
    \Phi_{\mathrm{in}}((\mathcal T_{\hat v}x)_t)\bigl(\psi_t(v)h\bigr) \\
    &=
    \Phi_{\mathrm{in}}(x_t)\bigl(\psi_t(\hat v)^{-1}\psi_t(v)h\bigr) \\
    &=
    \Phi_{\mathrm{in}}(x_t)\bigl(\psi_t(v-\hat v)h\bigr) \\
    &=
    \widetilde u_t[x](v-\hat v,h).
    \label{eq:appendix_trivial_lift_covariance}
\end{align}

For the non-trivial flow-aligned lift in Eq.~\eqref{eq:appendix_fir_lift}, we have
\begin{align}
    \widetilde u_t[x](v,h)
    &=
    \sum_{k=0}^{K-1}\sum_{a\in\mathcal N_G}
    U_{k,a}\,
    \Phi_{\mathrm{in}}(x_{t-k})
    \bigl(\psi_k(v)^{-1}\psi_t(v)h a\bigr) \\
    &=
    \sum_{k=0}^{K-1}\sum_{a\in\mathcal N_G}
    U_{k,a}\,
    \Phi_{\mathrm{in}}(x_{t-k})
    \bigl(\psi_{t-k}(v)h a\bigr).
    \label{eq:appendix_fir_lift_comoving}
\end{align}
Under the transformed input,
\begin{align}
    \widetilde u_t[\mathcal T_{\hat v}x](v,h)
    &=
    \sum_{k=0}^{K-1}\sum_{a\in\mathcal N_G}
    U_{k,a}\,
    \Phi_{\mathrm{in}}((\mathcal T_{\hat v}x)_{t-k})
    \bigl(\psi_k(v)^{-1}\psi_t(v)h a\bigr) \\
    &=
    \sum_{k=0}^{K-1}\sum_{a\in\mathcal N_G}
    U_{k,a}\,
    \Phi_{\mathrm{in}}(x_{t-k})
    \bigl(\psi_{t-k}(\hat v)^{-1}\psi_k(v)^{-1}\psi_t(v)h a\bigr) \\
    &=
    \sum_{k=0}^{K-1}\sum_{a\in\mathcal N_G}
    U_{k,a}\,
    \Phi_{\mathrm{in}}(x_{t-k})
    \bigl(\psi_{t-k}(\hat v)^{-1}\psi_{t-k}(v)h a\bigr) \\
    &=
    \sum_{k=0}^{K-1}\sum_{a\in\mathcal N_G}
    U_{k,a}\,
    \Phi_{\mathrm{in}}(x_{t-k})
    \bigl(\psi_{t-k}(v-\hat v)h a\bigr) \\
    &=
    \widetilde u_t[x](v-\hat v,h).
    \label{eq:appendix_fir_lift_covariance}
\end{align}
Thus both trivial and non-trivial flow-aligned input lifts transform by the same generator-axis shift.

\begin{theorem}[Flow equivariance of plain Flow-SSM]
\label{thm:plain_flow_mamba_equivariance}
Under the conditions above, the plain Flow-SSM hidden state is flow-equivariant in left-comoving coordinates:
\begin{equation}
    r_t[\mathcal T_{\hat v}x](v,h)
    =
    r_t[x](v-\hat v,h),
    \qquad \forall t,\ v,\hat v\in V,\ h\in G.
    \label{eq:appendix_plain_equivariance_r}
\end{equation}
The comoving readout satisfies the same transformation rule:
\begin{equation}
    \widetilde y_t[\mathcal T_{\hat v}x](v,h)
    =
    \widetilde y_t[x](v-\hat v,h).
    \label{eq:appendix_plain_equivariance_y}
\end{equation}
Equivalently, in original lifted coordinates,
\begin{equation}
    s_t[\mathcal T_{\hat v}x](v,g)
    =
    s_t[x]\bigl(v-\hat v,\psi_t(\hat v)^{-1}g\bigr).
    \label{eq:appendix_plain_equivariance_s}
\end{equation}
\end{theorem}

\begin{proof}
We prove Eq.~\eqref{eq:appendix_plain_equivariance_r} by induction on \(t\).

\paragraph{Base case.}
With zero initialization, \(r_0[x](v,h)=0\) and \(r_0[\mathcal T_{\hat v}x](v,h)=0\). Therefore
\begin{equation}
    r_0[\mathcal T_{\hat v}x](v,h)
    =
    r_0[x](v-\hat v,h).
\end{equation}

\paragraph{Inductive step.}
Assume that
\begin{equation}
    r_{t-1}[\mathcal T_{\hat v}x](v,h)
    =
    r_{t-1}[x](v-\hat v,h).
    \label{eq:appendix_induction_hyp_plain}
\end{equation}
Using the comoving recurrence Eq.~\eqref{eq:appendix_comoving_recurrence} under the transformed input,
\begin{align}
    r_t[\mathcal T_{\hat v}x](v,h)
    &=
    \widetilde A_t[\mathcal T_{\hat v}x](v,h)
    r_{t-1}[\mathcal T_{\hat v}x](v,h) \\
    &\quad+
    \widetilde B_t[\mathcal T_{\hat v}x](v,h)
    \widetilde u_t[\mathcal T_{\hat v}x](v,h).
\end{align}
By coefficient covariance, input-lift covariance, and the induction hypothesis,
\begin{align}
    r_t[\mathcal T_{\hat v}x](v,h)
    &=
    \widetilde A_t[x](v-\hat v,h)
    r_{t-1}[x](v-\hat v,h) \\
    &\quad+
    \widetilde B_t[x](v-\hat v,h)
    \widetilde u_t[x](v-\hat v,h).
\end{align}
The right-hand side is exactly Eq.~\eqref{eq:appendix_comoving_recurrence} evaluated at \((v-\hat v,h)\). Thus
\begin{equation}
    r_t[\mathcal T_{\hat v}x](v,h)
    =
    r_t[x](v-\hat v,h).
\end{equation}
This proves the induction.

For the readout, define \(\widetilde y_t[x](v,h):=y_t[x](v,\psi_t(v)h)\). Then
\begin{equation}
    \widetilde y_t[x](v,h)
    =
    \widetilde C_t[x](v,h)r_t[x](v,h)
    +
    \widetilde D_t[x](v,h)\widetilde u_t[x](v,h).
\end{equation}
Using covariance of \(\widetilde C_t\) and \(\widetilde D_t\), state equivariance, and input-lift covariance gives Eq.~\eqref{eq:appendix_plain_equivariance_y}.

Finally, converting back to original coordinates using Eq.~\eqref{eq:appendix_inverse_left_comoving_state},
\begin{align}
    s_t[\mathcal T_{\hat v}x](v,g)
    &=
    r_t[\mathcal T_{\hat v}x]\bigl(v,\psi_t(v)^{-1}g\bigr) \\
    &=
    r_t[x]\bigl(v-\hat v,\psi_t(v)^{-1}g\bigr).
\end{align}
Let \(w=v-\hat v\). Since \(s_t[x](w,g')=r_t[x](w,\psi_t(w)^{-1}g')\), choose
\begin{equation}
    g'=\psi_t(w)\psi_t(v)^{-1}g.
\end{equation}
Using \(\psi_t(\hat v)^{-1}\psi_t(v)=\psi_t(v-\hat v)\), we have
\begin{equation}
    \psi_t(w)\psi_t(v)^{-1}=\psi_t(\hat v)^{-1}.
\end{equation}
Therefore Eq.~\eqref{eq:appendix_plain_equivariance_s} follows.
\end{proof}

\subsection{Equivariance of Hierarchical Cross-Scale Communication}
\label{app:hierarchical_communication_equivariance}

We now prove that the static hierarchical extension~\cite{cohen2019general,cohen2018spherical} preserves equivariance when every cross-scale communicator is an intertwiner~\cite{cohen2019general}. The local recurrence at each scale pair follows from Theorem~\ref{thm:plain_flow_mamba_equivariance}; we therefore focus on the communication term.

\subsubsection{Hierarchical quotient spaces and shift representations}

Let \(V^\star\) be an ambient generator group and choose a subgroup chain
\begin{equation}
    \{0\}=M_0\subset M_1\subset\cdots\subset M_M\subset V^\star.
\end{equation}
The generator level \(m\) is
\begin{equation}
    V_m:=V^\star/M_m,
    \qquad
    \pi_m^V:V^\star\to V_m.
\end{equation}
Similarly, let \(G^\star\) be an ambient spatial group and choose normal subgroups
\begin{equation}
    \{e\}=N_0\triangleleft N_1\triangleleft\cdots\triangleleft N_L\triangleleft G^\star.
\end{equation}
The spatial level \(\ell\) is
\begin{equation}
    G_\ell:=G^\star/N_\ell,
    \qquad
    \pi_\ell^G:G^\star\to G_\ell.
\end{equation}
For an active scale pair \((m,\ell)\), the comoving state is
\begin{equation}
    r_t^{m,\ell}[x]\in\mathcal F(V_m\times G_\ell;\mathbb R^{N_{m,\ell}}).
\end{equation}
An ambient generator \(\hat v\in V^\star\) induces a shift on \(V_m\) through \(\pi_m^V(\hat v)\). Define
\begin{equation}
    (T_m(\hat v)r)(v,h)
    :=
    r\bigl(v-\pi_m^V(\hat v),h\bigr),
    \qquad v\in V_m,\ h\in G_\ell.
    \label{eq:appendix_Tm_definition}
\end{equation}
The target equivariance statement is
\begin{equation}
    r_t^{m,\ell}[\mathcal T_{\hat v}x]
    =
    T_m(\hat v)r_t^{m,\ell}[x].
    \label{eq:appendix_hier_target_equivariance}
\end{equation}

\subsubsection{Communication requirement}

For each active pair, write the hierarchical update as
\begin{equation}
    r_t^{m,\ell}
    =
    \operatorname{Local}_t^{m,\ell}
    +
    \eta_t^{m,\ell},
    \label{eq:appendix_hier_update}
\end{equation}
where \(\operatorname{Local}_t^{m,\ell}\) is the within-scale Flow-SSM update and
\begin{equation}
    \eta_t^{m,\ell}[x]
    :=
    \sum_{(p,q)\to(m,\ell)}
    K_{(p,q)\to(m,\ell)}r_{t-1}^{p,q}[x].
    \label{eq:appendix_cross_scale_message}
\end{equation}
The communicator has type
\begin{equation}
    K_{(p,q)\to(m,\ell)}:
    \mathcal F(V_p\times G_q;\mathbb R^{N_{p,q}})
    \to
    \mathcal F(V_m\times G_\ell;\mathbb R^{N_{m,\ell}}).
\end{equation}
Because \(\eta_t^{m,\ell}\) is added directly to the target state update, it must transform under the same target representation \(T_m\). Therefore we require
\begin{equation}
    K_{(p,q)\to(m,\ell)}T_p(\hat v)
    =
    T_m(\hat v)K_{(p,q)\to(m,\ell)},
    \qquad \forall \hat v\in V^\star.
    \label{eq:appendix_intertwiner_requirement}
\end{equation}
This is precisely the intertwining relation between the source and target shift representations.

\begin{lemma}[Equivariance of cross-scale messages]
\label{lem:appendix_message_equivariance}
Suppose every communicator satisfies Eq.~\eqref{eq:appendix_intertwiner_requirement}. If every source state satisfies
\begin{equation}
    r_{t-1}^{p,q}[\mathcal T_{\hat v}x]
    =
    T_p(\hat v)r_{t-1}^{p,q}[x],
\end{equation}
then the total message into \((m,\ell)\) satisfies
\begin{equation}
    \eta_t^{m,\ell}[\mathcal T_{\hat v}x]
    =
    T_m(\hat v)\eta_t^{m,\ell}[x].
    \label{eq:appendix_message_equivariance}
\end{equation}
\end{lemma}

\begin{proof}
Using the definition of the message,
\begin{align}
    \eta_t^{m,\ell}[\mathcal T_{\hat v}x]
    &=
    \sum_{(p,q)\to(m,\ell)}
    K_{(p,q)\to(m,\ell)}r_{t-1}^{p,q}[\mathcal T_{\hat v}x] \\
    &=
    \sum_{(p,q)\to(m,\ell)}
    K_{(p,q)\to(m,\ell)}T_p(\hat v)r_{t-1}^{p,q}[x] \\
    &=
    \sum_{(p,q)\to(m,\ell)}
    T_m(\hat v)K_{(p,q)\to(m,\ell)}r_{t-1}^{p,q}[x] \\
    &=
    T_m(\hat v)
    \sum_{(p,q)\to(m,\ell)}
    K_{(p,q)\to(m,\ell)}r_{t-1}^{p,q}[x] \\
    &=
    T_m(\hat v)\eta_t^{m,\ell}[x].
\end{align}
\end{proof}

\begin{theorem}[Flow equivariance of static hierarchical Flow-SSM]
\label{thm:hierarchical_flow_mamba_equivariance}
Suppose each active scale pair satisfies the local Flow-SSM equivariance conditions at its quotient level, and suppose every cross-scale communicator satisfies the intertwining relation in Eq.~\eqref{eq:appendix_intertwiner_requirement}. Then the static hierarchical Flow-SSM state is flow-equivariant at every active scale pair:
\begin{equation}
    r_t^{m,\ell}[\mathcal T_{\hat v}x]
    =
    T_m(\hat v)r_t^{m,\ell}[x],
    \qquad \forall (m,\ell),\ t,\ \hat v\in V^\star.
    \label{eq:appendix_hier_equivariance}
\end{equation}
Equivalently,
\begin{equation}
    r_t^{m,\ell}[\mathcal T_{\hat v}x](v,h)
    =
    r_t^{m,\ell}[x]\bigl(v-\pi_m^V(\hat v),h\bigr).
\end{equation}
\end{theorem}

\begin{proof}
We prove the claim by induction over time, simultaneously for all active scale pairs.

\paragraph{Base case.}
With zero initialization, \(r_0^{m,\ell}[x]\equiv 0\) for every active pair. Hence
\begin{equation}
    r_0^{m,\ell}[\mathcal T_{\hat v}x]
    =
    T_m(\hat v)r_0^{m,\ell}[x].
\end{equation}

\paragraph{Inductive step.}
Assume that at time \(t-1\), every active source pair satisfies
\begin{equation}
    r_{t-1}^{p,q}[\mathcal T_{\hat v}x]
    =
    T_p(\hat v)r_{t-1}^{p,q}[x].
\end{equation}
Fix a target pair \((m,\ell)\). Under the transformed input,
\begin{equation}
    r_t^{m,\ell}[\mathcal T_{\hat v}x]
    =
    \operatorname{Local}_t^{m,\ell}[\mathcal T_{\hat v}x]
    +
    \eta_t^{m,\ell}[\mathcal T_{\hat v}x].
\end{equation}
The local term is equivariant by the scale-wise version of Theorem~\ref{thm:plain_flow_mamba_equivariance}:
\begin{equation}
    \operatorname{Local}_t^{m,\ell}[\mathcal T_{\hat v}x]
    =
    T_m(\hat v)\operatorname{Local}_t^{m,\ell}[x].
\end{equation}
The message term is equivariant by Lemma~\ref{lem:appendix_message_equivariance}:
\begin{equation}
    \eta_t^{m,\ell}[\mathcal T_{\hat v}x]
    =
    T_m(\hat v)\eta_t^{m,\ell}[x].
\end{equation}
Therefore
\begin{align}
    r_t^{m,\ell}[\mathcal T_{\hat v}x]
    &=
    T_m(\hat v)\operatorname{Local}_t^{m,\ell}[x]
    +
    T_m(\hat v)\eta_t^{m,\ell}[x] \\
    &=
    T_m(\hat v)
    \bigl(\operatorname{Local}_t^{m,\ell}[x]+\eta_t^{m,\ell}[x]\bigr) \\
    &=
    T_m(\hat v)r_t^{m,\ell}[x].
\end{align}
This completes the induction.
\end{proof}

\subsection{An Exact Quotient-Pullback Communicator}
\label{app:exact_quotient_pullback_communicator}

We now give a concrete communicator satisfying Eq.~\eqref{eq:appendix_intertwiner_requirement}. Suppose the source pair \((p,q)\) is coarser than the target pair \((m,\ell)\). Then there are quotient maps
\begin{equation}
    \pi_{m\to p}^V:V_m\to V_p,
    \qquad
    \pi_{\ell\to q}^G:G_\ell\to G_q.
\end{equation}
Define the coarse-to-fine communicator
\begin{equation}
    \bigl(K_{(p,q)\to(m,\ell)}r\bigr)(v,h)
    :=
    W_{(p,q)\to(m,\ell)}
    r\bigl(\pi_{m\to p}^V(v),\pi_{\ell\to q}^G(h)\bigr),
    \label{eq:appendix_quotient_pullback_communicator}
\end{equation}
where \(W_{(p,q)\to(m,\ell)}\in\mathbb R^{N_{m,\ell}\times N_{p,q}}\) is a learned channel matrix. The target fine cell \((v,h)\) reads from the source coarse cell \((\pi_{m\to p}^V(v),\pi_{\ell\to q}^G(h))\) and then applies a learned channel mixing.

\paragraph{Proposition.}
The quotient-pullback communicator in Eq.~(102) is an exact intertwiner.

\label{lem:appendix_quotient_pullback_intertwiner}
That is, 
\begin{equation}
    K_{(p,q)\to(m,\ell)}T_p(\hat v)
    =
    T_m(\hat v)K_{(p,q)\to(m,\ell)},
    \qquad \forall \hat v\in V^\star.
\end{equation}

\begin{proof}
For brevity write \(K=K_{(p,q)\to(m,\ell)}\) and \(W=W_{(p,q)\to(m,\ell)}\). Then
\begin{align}
    (KT_p(\hat v)r)(v,h)
    &=
    W(T_p(\hat v)r)
    \bigl(\pi_{m\to p}^V(v),\pi_{\ell\to q}^G(h)\bigr) \\
    &=
    Wr\bigl(\pi_{m\to p}^V(v)-\pi_p^V(\hat v),\pi_{\ell\to q}^G(h)\bigr).
\end{align}
Because the quotient projection is compatible with generator shifts,
\begin{equation}
    \pi_{m\to p}^V(v)-\pi_p^V(\hat v)
    =
    \pi_{m\to p}^V\bigl(v-\pi_m^V(\hat v)\bigr).
\end{equation}
Therefore
\begin{align}
    (KT_p(\hat v)r)(v,h)
    &=
    Wr\bigl(\pi_{m\to p}^V(v-\pi_m^V(\hat v)),\pi_{\ell\to q}^G(h)\bigr) \\
    &=
    (Kr)\bigl(v-\pi_m^V(\hat v),h\bigr) \\
    &=
    (T_m(\hat v)Kr)(v,h).
\end{align}
Thus \(KT_p(\hat v)=T_m(\hat v)K\), proving the claim.
\end{proof}

\paragraph{Why this communicator is natural.}
The communicator in Eq.~\eqref{eq:appendix_quotient_pullback_communicator} is a quotient pullback: each fine cell receives information from the coarse cell containing it. It uses only fixed quotient maps and a learned channel matrix, so it introduces no input-dependent routing that could break the equivariance relation. The quotient map commutes with generator shifts, and the channel matrix acts only on features, not on generator or spatial coordinates. Therefore ``shift then communicate'' and ``communicate then shift'' are exactly the same operation.

\section{Experiment Details}
\label{app:exp_detail}

\subsection{Moving and Rotating MNIST}

\paragraph{Dataset and task.}
We use Moving MNIST and Rotating MNIST\cite{srivastava2015unsupervised,keller2025fernn} as controlled sequence prediction benchmarks with known flow structure. Each sequence is constructed by compositing two MNIST digits on a shared canvas and evolving them under independently sampled constant motions.

For Moving MNIST, each frame has shape
\[
x_t\in\mathbb{R}^{1\times 28\times 28},
\]
and each digit follows a constant two-dimensional translation velocity sampled from
\[
V_T=\{(v_x,v_y):v_x,v_y\in\{-2,-1,0,1,2\}\}.
\]
For Rotating MNIST, each frame has shape
\[
x_t\in\mathbb{R}^{1\times 34\times 34},
\]
and each digit rotates with a constant angular velocity sampled from
\[
V_R=\{-40,-20,0,20,40\},
\]
where each element is measured in degrees per frame.

In both benchmarks, the model observes the first \(T_{\mathrm{in}}=10\) frames and predicts future frames under two direct forecasting protocols:
\[
10\to10
\qquad\text{and}\qquad
10\to50.
\]
The \(10\to10\) setting uses sequences of total length \(20\), with
\[
X_{\mathrm{in}}\in\mathbb{R}^{10\times C\times H\times W},
\qquad
X_{\mathrm{out}}\in\mathbb{R}^{10\times C\times H\times W}.
\]
The \(10\to50\) setting uses sequences of total length \(60\), with
\[
X_{\mathrm{in}}\in\mathbb{R}^{10\times C\times H\times W},
\qquad
X_{\mathrm{out}}\in\mathbb{R}^{50\times C\times H\times W}.
\]
Thus, the long-horizon setting is trained directly under the \(10\to50\) protocol rather than evaluated only as zero-shot extrapolation from a \(10\to10\) model.

\paragraph{Implementation details (Moving MNIST).}
For Moving MNIST, let \(x_t\in\mathbb{R}^{B\times C\times H\times W}\) denote the input frame at time \(t\). Let \(M_T=|V_T|\).

\textbf{FERNN.}
Let \(C_h\) denote the hidden width. FERNN lifts the hidden state over the translation generator set:
\[
h_t\in\mathbb{R}^{B\times M_T\times C_h\times H\times W}.
\]
Given \(x_t\), an input convolution produces \(u_t=\mathrm{Conv}_u(x_t)\), which is shared across velocity branches. For each branch \(v\in V_T\), the previous hidden state is transported by the one-step translation
\[
\tilde h_{t-1}^{(v)}(p)=h_{t-1}^{(v)}(p-v),
\]
and then updated by a shared convolutional recurrence:
\[
h_t^{(v)}
=
\sigma\!\left(
u_t+\mathrm{Conv}_h(\tilde h_{t-1}^{(v)})
\right),
\qquad v\in V_T.
\]
The branch dimension is reduced by max-pooling and decoded into the next frame:
\[
f_t=\max_{v\in V_T} h_t^{(v)},
\qquad
\hat x_{t+1}=g_\theta(f_t).
\]

\textbf{Flow-SSM.}
Flow-SSM uses the same translation branch set \(V_T\), but replaces the convolutional recurrence with a selective state-space update. The frame encoder gives
\[
u_t=\mathrm{Enc}(x_t)\in\mathbb{R}^{B\times D\times H\times W},
\]
and the lifted recurrent state is
\[
s_t\in\mathbb{R}^{B\times M_T\times N\times H\times W}.
\]
From \(u_t\), the model generates branch-shared selective fields \(\Delta_t,B_t,C_t\). With a stable diagonal parameterization
\[
A=-\exp(\log A_{\mathrm{real}}),
\qquad
\bar A_t=\exp(\Delta_t\odot A),
\]
each branch first transports its previous state,
\[
\tilde s_{t-1}^{(v)}(p)=s_{t-1}^{(v)}(p-v),
\]
and then applies the selective update
\[
s_t^{(v)}
=
\bar A_t\odot \mathrm{Mix}(\tilde s_{t-1}^{(v)})
+
\Delta_t\odot (B_tu_t).
\]
The branch-wise readout is
\[
y_t^{(v)}
=
C_t s_t^{(v)}
+
D_{\mathrm{skip}}u_t,
\]
followed by branch max-pooling and decoding:
\[
f_t=\max_{v\in V_T} y_t^{(v)},
\qquad
\hat x_{t+1}=g_\theta(f_t).
\]
Thus, FERNN and Flow-SSM use the same moving reference frames, while Flow-SSM replaces the additive convolutional recurrent update with branch-shared selective state-space dynamics.

For Moving MNIST, we use
\[
C=1,\qquad H=W=28,\qquad T_{\mathrm{in}}=10,\qquad T_{\mathrm{pred}}\in\{10,50\},
\]
\[
V_T=\{-2,-1,0,1,2\}\times\{-2,-1,0,1,2\},
\qquad M_T=25.
\]
For Moving MNIST Flow-SSM, we set
\[
D=64,\qquad N=32.
\]

\paragraph{Implementation details (Rotating MNIST).}
For Rotating MNIST, let \(x_t\in\mathbb{R}^{B\times C\times H\times W}\) denote the input frame at time \(t\), and let \(N_{\mathrm{rot}}\) be the number of discrete orientation channels.

\textbf{FERNN.}
Let \(C_h\) be the base hidden width and define \(C_{\mathrm{rot}}=C_hN_{\mathrm{rot}}\). The rotating FERNN lifts the hidden state over angular velocity branches:
\[
h_t\in\mathbb{R}^{B\times M_R\times C_{\mathrm{rot}}\times H\times W}.
\]
The input frame is mapped into a rotation-lifted feature field \(u_t=\Gamma_u(x_t)\), which is shared across angular branches. For each \(\omega\in V_R\), the branch transport consists of a cyclic shift of the orientation channels and a spatial rotation by the one-step angle. Denote this combined action by \(T_\omega\):
\[
\tilde h_{t-1}^{(\omega)}
=
T_\omega h_{t-1}^{(\omega)}.
\]
The recurrent update is
\[
h_t^{(\omega)}
=
\sigma\!\left(
u_t+\Gamma_h(\tilde h_{t-1}^{(\omega)})
\right),
\qquad \omega\in V_R,
\]
where \(\Gamma_u\) and \(\Gamma_h\) are rotation-equivariant convolutional maps. The angular branches are fused by max-pooling and decoded:
\[
f_t=\max_{\omega\in V_R} h_t^{(\omega)},
\qquad
\hat x_{t+1}=g_\theta(f_t).
\]

\textbf{Flow-SSM.}
Rotation Flow-SSM keeps the same angular branch structure and transport operator \(T_\omega\), but uses a selective state-space recurrence in the rotation-lifted feature space. Let \(D\) denote the base feature width and set \(C_{\mathrm{rot}}=DN_{\mathrm{rot}}\). The encoded feature and recurrent state are
\[
u_t\in\mathbb{R}^{B\times C_{\mathrm{rot}}\times H\times W},
\qquad
s_t\in\mathbb{R}^{B\times M_R\times C_{\mathrm{rot}}\times H\times W}.
\]
The model predicts branch-shared scalar gate fields \(\Delta_t,b_t,c_t\), where each scalar gate acts uniformly over the \(N_{\mathrm{rot}}\) orientation channels within a feature block. With
\[
A=-\exp(\log A_{\mathrm{real}}),
\qquad
\bar A_t=\exp(\Delta_t\odot A),
\]
each branch is updated by
\[
\tilde s_{t-1}^{(\omega)}
=
T_\omega s_{t-1}^{(\omega)},
\]
\[
s_t^{(\omega)}
=
\bar A_t\odot \mathrm{Mix}(\tilde s_{t-1}^{(\omega)})
+
b_t\odot u_t.
\]
The branch readout is
\[
y_t^{(\omega)}
=
c_t\odot s_t^{(\omega)}
+
\alpha\odot u_t,
\]
where \(\alpha\) is a learned skip scale. Finally,
\[
f_t=\max_{\omega\in V_R} y_t^{(\omega)},
\qquad
\hat x_{t+1}=g_\theta(f_t).
\]
Thus, compared with rotating FERNN, rotating Flow-SSM keeps the same branch-wise rotation transport, but replaces the convolutional recurrence by a selective state-space update.

For Rotating MNIST, we use
\[
C=1,\qquad H=W=34,\qquad T_{\mathrm{in}}=10,\qquad T_{\mathrm{pred}}\in\{10,50\},
\]
\[
V_R=\{-40,-20,0,20,40\},
\qquad M_R=5.
\]
For Rotating MNIST Flow-SSM, we set
\[
D=32,\qquad N_{\mathrm{rot}}=8,
\]
so that
\[
C_{\mathrm{rot}}=256.
\]

\paragraph{Training and evaluation.}
All Moving and Rotating MNIST experiments are trained with mean squared error loss:
\[
\mathcal{L}
=
\frac{1}{T_{\mathrm{pred}}HW}
\sum_{t=1}^{T_{\mathrm{pred}}}
\|\hat x_t-x_t\|_2^2.
\]
All models are trained for \(200\) epochs with learning rate \(10^{-4}\). We report test MSE averaged over all predicted frames. Therefore, for \(10\to10\), the metric is averaged over \(10\) predicted frames, while for \(10\to50\), it is averaged over \(50\) predicted frames.

\paragraph{More results.}
We additionally provide qualitative long-horizon predictions under the directly trained \(10\to50\) protocol. The examples visualize selected frames from the 50-step rollout and compare the predicted sequence against the ground-truth trajectory. These visualizations complement the MSE results by showing whether the models preserve the prescribed translation or rotation structure over extended autoregressive prediction.

\begin{figure}
    \centering
    \includegraphics[width=0.3\linewidth]{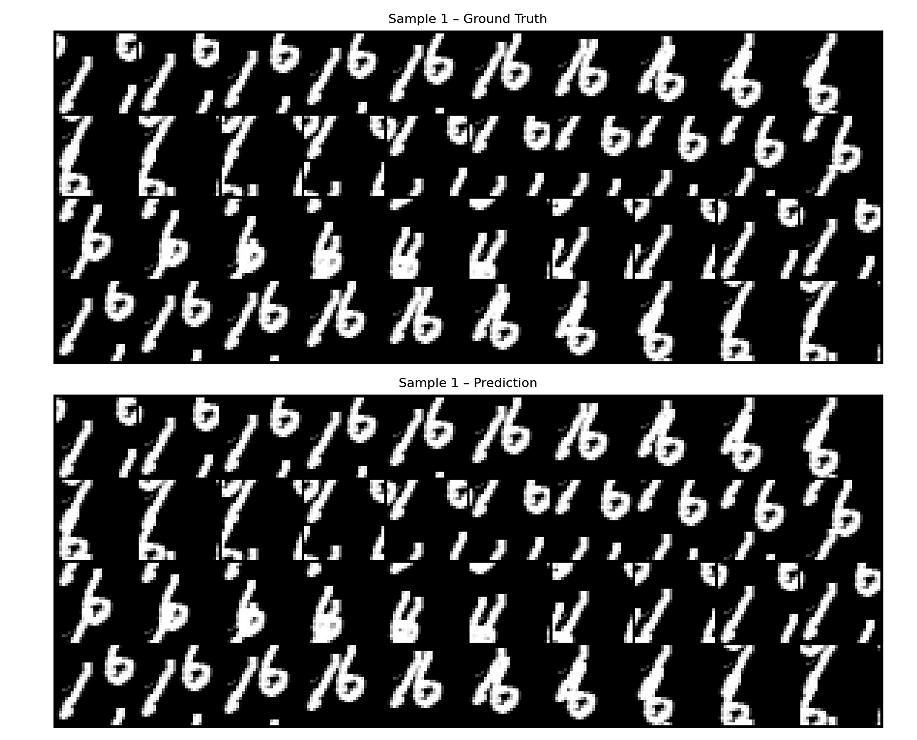}
    \caption{Qualitative long-horizon prediction on Moving MNIST under the directly trained \(10\to50\) protocol.
    Selected frames from the 50 predicted future steps are shown.}
    \label{fig:moving}
\end{figure}

\begin{figure}
    \centering
    \includegraphics[width=1.0\linewidth]{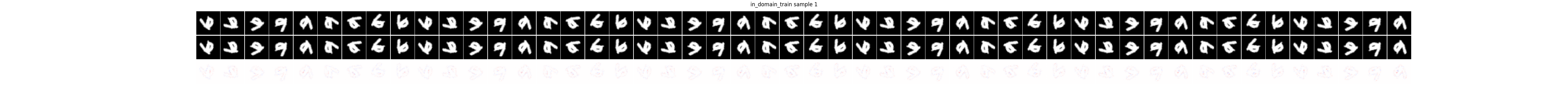}
    \caption{Qualitative long-horizon prediction on Rotating MNIST under the directly trained \(10\to50\) protocol.
    Selected frames from the 50 predicted future steps are shown.}
    \label{fig:rotating}
\end{figure}

\subsection{KTH motion recognition}

\paragraph{Dataset and induced-motion construction.}
We use the person-based KTH\cite{schuldt2004recognizing,keller2025fernn} split: subjects \(1\text{--}16\) for training, \(17\text{--}20\) for validation, and \(21\text{--}25\) for testing. Each video is converted to grayscale, resized to \(32\times32\), normalized to \([0,1]\), and sampled as a \(T=16\)-frame clip with temporal stride \(2\).

For the induced-motion setting, each sampled clip is assigned a constant translation velocity
\[
v=(v_y,v_x)\in V_i,
\]
where \(V_i\) is one of the velocity sets defined in the main text. The entire frame is translated by the same accumulated displacement at each time step. Concretely, if \(x_t\) denotes the original frame at clip time \(t\), the motion-augmented frame is
\[
\tilde x_t(p_y,p_x)
=
x_t\!\left((p_y-t v_y)\bmod H,\ (p_x-t v_x)\bmod W\right).
\]
Thus, every pixel follows the same prescribed translation flow. The modulo operation implements circular spatial padding: pixels shifted beyond one image boundary re-enter from the opposite boundary, so the transformation is a global translation on a discrete torus rather than a crop with zero padding. This construction aligns the data augmentation with the circular branch transport used by the flow-aware recurrent models.

\paragraph{Implementation details.}
Let
\[
X\in\mathbb{R}^{B\times T\times C\times H\times W}
\]
denote an input clip. Let \(V_{\mathrm{model}}\) be the velocity-branch set used by a flow-aware model, and let \(M=|V_{\mathrm{model}}|\).

\textbf{Plain Mamba.}
Plain Mamba removes the velocity branch dimension and therefore does not explicitly transport memory across space. Each frame is first encoded by a small convolutional encoder,
\[
u_t=\mathrm{Enc}(x_t)\in\mathbb{R}^{B\times D\times H\times W}.
\]
The model then applies a spatial selective state-space update with a single recurrent state
\[
s_t\in\mathbb{R}^{B\times N\times H\times W}.
\]
In contrast to the flow-aware models below, the state \(s_t\) remains at fixed spatial coordinates. After processing the full clip, the last-frame feature is globally average-pooled and fed to a linear classifier:
\[
\hat y=\mathrm{FC}\!\left(\mathrm{GAP}(u_T)\right)\in\mathbb{R}^{6}.
\]
This baseline tests the effect of Mamba-style selective recurrence without flow-aligned memory transport.

\textbf{FERNN.}
The FERNN classifier lifts its recurrent hidden state over the velocity branch set:
\[
h_t^\ell\in\mathbb{R}^{B\times M\times C_h\times H\times W},
\]
where \(\ell\) indexes recurrent layers and \(C_h\) is the hidden width. For the first layer, the input frame is encoded by a convolutional input map and copied to every velocity branch:
\[
u_t^{1}(v)=\mathrm{Enc}(x_t),
\qquad v\in V_{\mathrm{model}}.
\]
For each branch \(v=(v_y,v_x)\), the previous hidden state is transported by one step before the recurrent update:
\[
\tilde h_{t-1}^{\ell,v}(p)
=
h_{t-1}^{\ell,v}(p-v).
\]
In implementation, this transport is realized by fixed shift kernels with circular padding, so the branch state is shifted on the same discrete torus used by the induced-motion augmentation. The recurrent update is
\[
h_t^{\ell,v}
=
\tanh\!\left(
u_t^\ell(v)
+
W_h^\ell * \tilde h_{t-1}^{\ell,v}
\right),
\qquad v\in V_{\mathrm{model}},
\]
where \(W_h^\ell\) is shared across velocity branches. For deeper layers, \(u_t^\ell(v)\) is obtained by applying a convolutional input map to the previous layer's branch-wise hidden output.

The FERNN recurrent block returns branch-indexed features for all time steps. For classification, we take the last time step, pool over velocity branches, and then apply global average pooling and a linear classifier:
\[
z_T=\max_{v\in V_{\mathrm{model}}} h_T^{v},
\qquad
\hat y=\mathrm{FC}\!\left(\mathrm{GAP}(z_T)\right)\in\mathbb{R}^{6}.
\]
In our KTH experiments, the FERNN hidden width is \(C_h=128\).

\textbf{Flow-SSM.}
Flow-SSM uses the same velocity-branch interpretation as FERNN, but replaces the convolutional recurrent update with a branch-shared selective state-space update. Each frame is encoded as
\[
u_t=\mathrm{Enc}(x_t)\in\mathbb{R}^{B\times D\times H\times W}.
\]
At layer \(\ell\), the lifted state is
\[
s_t^\ell\in\mathbb{R}^{B\times M\times N\times H\times W}.
\]
From the current feature \(u_t^\ell\), the model generates branch-shared selective fields
\[
\Delta_t^\ell,\quad B_t^\ell,\quad C_t^\ell,
\]
which are shared across all velocity branches. The diagonal continuous-time state matrix is parameterized as
\[
A=-\exp(\log A_{\mathrm{real}}),
\qquad
\bar A_t^\ell=\exp(\Delta_t^\ell\odot A).
\]

For each branch \(v\), the previous state is first transported:
\[
\tilde s_{t-1}^{\ell,v}(p)
=
s_{t-1}^{\ell,v}(p-v),
\]
then mixed spatially and updated by
\[
s_t^{\ell,v}
=
\bar A_t^\ell\odot \mathrm{Mix}(\tilde s_{t-1}^{\ell,v})
+
\Delta_t^\ell\odot (B_t^\ell u_t^\ell).
\]
The branch-wise readout is
\[
y_t^{\ell,v}
=
C_t^\ell s_t^{\ell,v}
+
\mathrm{Skip}(u_t^\ell).
\]
Between Flow-SSM layers, the velocity branches are fused by max-pooling:
\[
u_t^{\ell+1}
=
\max_{v\in V_{\mathrm{model}}} y_t^{\ell,v}.
\]
For classification, we use the final time step, pool over velocity branches, and apply global average pooling followed by a linear classifier:
\[
z_T=\max_{v\in V_{\mathrm{model}}} y_T^{v},
\qquad
\hat y=\mathrm{FC}\!\left(\mathrm{GAP}(z_T)\right)\in\mathbb{R}^{6}.
\]
In our KTH experiments, Flow-SSM uses \(D=40\), \(N=6\), and three recurrent layers. The selective fields are shared across velocity branches, so increasing the number of velocity branches mainly increases activation memory and computation rather than duplicating the model parameters.

\paragraph{Training and evaluation.}
All six KTH runs reported in the main text use a resampled induced-motion protocol. During training, the induced velocity of a clip is sampled when the clip is accessed, rather than fixed once for each underlying KTH subsequence. This removes deterministic clip--velocity associations and gives a stricter evaluation of motion robustness. All compared models are trained under the same protocol.

For evaluation, we use \(\texttt{eval\_repeat}=4\), corresponding to four temporal windows per valid action segment. The evaluation velocity set is determined by the reported setting, e.g., \(V_1\to V_2\) evaluates clips with induced velocities from \(V_2\). Models are trained with cross-entropy loss for six-way action classification:
\[
\mathcal{L}_{\mathrm{cls}}
=
-\log p_\theta(y\mid X).
\]
We report test accuracy from the checkpoint selected by validation accuracy.

\paragraph{Branch-level analysis.}
For FERNN and Flow-SSM, the final recurrent representation is indexed by velocity branches. Let
\[
Y_i(v)\in\mathbb{R}^{D\times H\times W}
\]
denote the final branch feature of sample \(i\) for velocity branch \(v\). We measure the importance of a branch by its average activation magnitude:
\[
E_i(v)
=
\operatorname{mean}_{d,h,w}\left|Y_i(v,d,h,w)\right|.
\]
Let \(v_i^\star\) be the induced velocity used to generate sample \(i\). If \(v_i^\star\) is represented in the model branch set, we use the corresponding branch as the ground-truth branch; otherwise, it is mapped to the nearest branch in the model velocity lattice. In the reported \(V_2\)-branch experiments, the test velocities are represented by the model lattice.

Hit@1 measures whether the ground-truth branch has the largest energy:
\[
\mathrm{Hit@1}
=
\frac{1}{N_{\mathrm{test}}}
\sum_i
\mathbf{1}
\left[
v_i^\star
=
\arg\max_{v} E_i(v)
\right].
\]
Top-5 measures whether the ground-truth branch appears among the five highest-energy branches:
\[
\mathrm{Top5}
=
\frac{1}{N_{\mathrm{test}}}
\sum_i
\mathbf{1}
\left[
v_i^\star\in \operatorname{Top5}_{v} E_i(v)
\right].
\]
For Drop-GT Acc., we mask the ground-truth velocity branch before the final branch pooling and recompute classification accuracy:
\[
\hat y_i^{\mathrm{drop}}
=
\Phi\!\left(X_i;\,Y_i(v_i^\star)=0\right).
\]
This diagnostic tests whether the model stores action-relevant information only in the flow-consistent branch or distributes it across nearby and alternative moving reference frames. A higher Drop-GT accuracy indicates stronger robustness after removing the most directly aligned branch.

\subsection{UCF101 Natural-Video Prediction}

\textbf{Dataset and task.}
We use UCF101 to evaluate video prediction on natural motion sequences.
We adopt the official split 1, reserving 10\% of the training videos for validation.
Each video is sampled into 12 RGB frames with temporal stride 2, resized and cropped to $64\times64$.
Models observe 8 frames and autoregressively predict the next 4 frames.

\textbf{Implementation details.}
We compare Mamba, FERNN, and Flow-SSM using a shared convolutional encoder-decoder architecture.
Flow-SSM uses feature dimension $D=64$, state dimension $N=16$, and a translation velocity grid
\[
V=\{-1,0,1\}\times\{-1,0,1\}.
\]
Each velocity branch transports its recurrent state in latent space, with selective parameters shared across branches.
Branch outputs are aggregated by max-pooling.

\textbf{Training and evaluation.}
All models are trained using AdamW with learning rate $3\times10^{-4}$ and batch size 32.
We minimize the mean L1 prediction loss without teacher forcing and select checkpoints by validation MSE.
We report PSNR, SSIM, and final-frame PSNR.
To examine performance under stronger motion, we additionally evaluate the highest-motion third of test clips, ranked by mean absolute grayscale frame differences in the observed context.

\textbf{Results.}
Table~\ref{tab:ucf101_prediction} summarizes the prediction results.
Flow-SSM consistently outperforms both baselines across all metrics.
The improvement is particularly pronounced on high-motion sequences, supporting the benefit of flow-aligned recurrence for natural video prediction.

\begin{table}[t]
\centering
\caption{UCF101 video prediction results. Higher is better for all metrics.}
\label{tab:ucf101_prediction}
\resizebox{\linewidth}{!}{%
\begin{tabular}{lcccccc}
\toprule
Model
& PSNR $\uparrow$
& SSIM $\uparrow$
& Last PSNR $\uparrow$
& High-motion PSNR $\uparrow$
& High-motion SSIM $\uparrow$
& High-motion Last PSNR $\uparrow$ \\
\midrule
Mamba
& 19.874 & 0.679 & 18.989 & 17.416 & 0.554 & 16.407 \\
FERNN
& 19.738 & 0.673 & 18.755 & 17.278 & 0.556 & 16.272 \\
\textbf{Flow-SSM}
& \textbf{21.064}
& \textbf{0.717}
& \textbf{20.651}
& \textbf{19.106}
& \textbf{0.644}
& \textbf{17.945} \\
\bottomrule
\end{tabular}%
}
\end{table}

\subsection{SEVIR forecast}

\paragraph{Dataset and forecasting task.}
We use the VIL modality of SEVIR for radar nowcasting. SEVIR is a storm-event imagery dataset constructed from spatially and temporally aligned meteorological observations, including GOES-16 satellite channels, NEXRAD radar-derived VIL mosaics, and lightning measurements \cite{veillette2020sevir}. Each SEVIR event covers a \(384\,\mathrm{km}\times384\,\mathrm{km}\) region over a 4-hour time window. In this work, we focus only on the VIL sequence, since it directly represents the radar-observed convective storm structure used for precipitation nowcasting.
\begin{figure}[t]
    \centering

    \begin{subfigure}{0.36\linewidth}
        \centering
        \includegraphics[width=\linewidth]{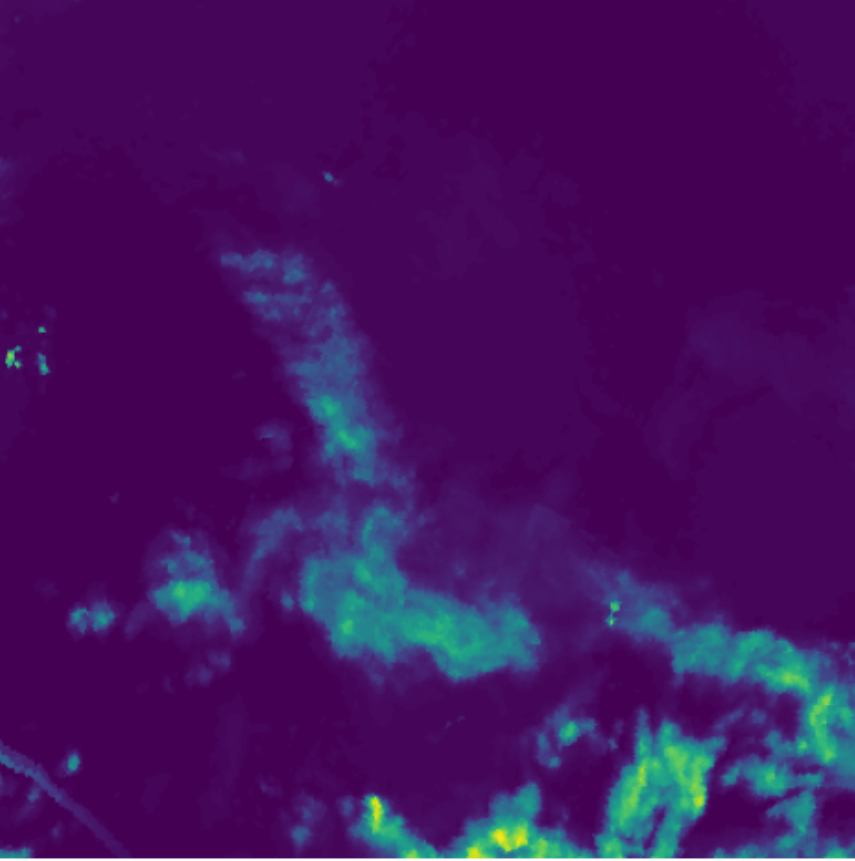}
    \end{subfigure}
    \hspace{0.05\linewidth}
    \begin{subfigure}{0.36\linewidth}
        \centering
        \includegraphics[width=\linewidth]{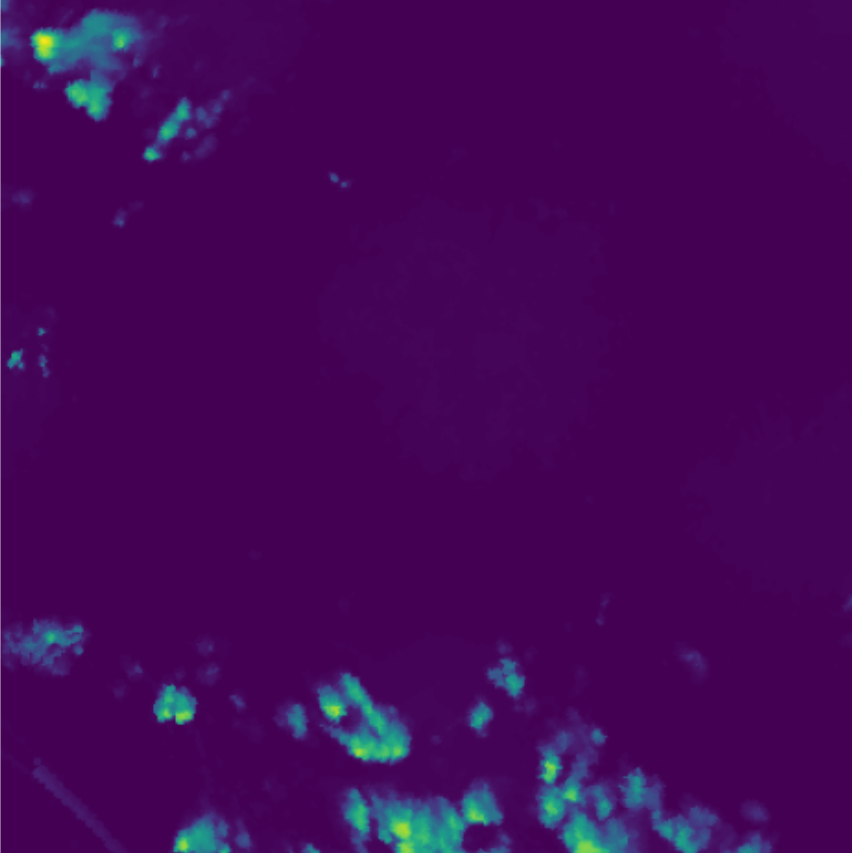}
    \end{subfigure}

    \caption{Examples of SEVIR VIL radar observations. Brighter regions indicate stronger convective intensity.}
    \label{fig:sevir tasks}
\end{figure}
VIL, or vertically integrated liquid, is a radar-derived estimate of liquid water content obtained from the vertical profile of radar reflectivity \cite{noaa_vil}. Intuitively, larger VIL values indicate stronger vertically integrated precipitation or convective intensity. We represent each VIL event as a single-channel radar sequence
\[
Z\in\mathbb{R}^{T_{\mathrm{all}}\times 1\times H\times W}.
\]
From each event, we construct an input--target pair
\[
X=Z_{1:T_{\mathrm{in}}}\in\mathbb{R}^{T_{\mathrm{in}}\times 1\times H\times W},
\qquad
Y=Z_{T_{\mathrm{in}}+1:T_{\mathrm{in}}+T_{\mathrm{pred}}}
\in\mathbb{R}^{T_{\mathrm{pred}}\times 1\times H\times W}.
\]
We write \(a\to b\) to denote the protocol with \(T_{\mathrm{in}}=a\) observed frames and \(T_{\mathrm{pred}}=b\) predicted frames. The main training setting is \(8\to8\), and we additionally evaluate longer forecasting behavior under \(12\to12\).

We use year-based train/validation/test splits built from the indexed SEVIR events. During training, VIL values are normalized using the \(\texttt{zero\_one\_255}\) convention,
\[
Z_{\mathrm{norm}} = Z/255.
\]
For threshold-based evaluation, predictions are mapped back to the original VIL scale. We report the critical success index (CSI) at thresholds \(74\) and \(133\). For a threshold \(\tau\), pixels are classified as active if their VIL value is at least \(\tau\). Let \(\mathrm{TP}_\tau\), \(\mathrm{FP}_\tau\), and \(\mathrm{FN}_\tau\) denote the number of hit, false-alarm, and missed active pixels. Then
\[
\mathrm{CSI}_{\tau}
=
\frac{\mathrm{TP}_{\tau}}
{\mathrm{TP}_{\tau}+\mathrm{FP}_{\tau}+\mathrm{FN}_{\tau}}.
\]
We use \(\mathrm{CSI}_{74}\) to measure prediction quality for moderate-to-strong radar echoes and \(\mathrm{CSI}_{133}\) to emphasize stronger convective regions.

\paragraph{Implementation details.}
All SEVIR models use the same forecasting interface. Given an input VIL sequence \(X\), a pyramid encoder maps it into a three-level latent sequence
\[
X
\;\xrightarrow{\mathrm{PyramidEncoder}}\;
\{z_{1:T_{\mathrm{in}}}^{0},z_{1:T_{\mathrm{in}}}^{1},z_{1:T_{\mathrm{in}}}^{2}\},
\]
where \(\ell=0\) denotes the finest latent level and \(\ell=1,2\) denote progressively coarser levels. A temporal core scans the context latents and rolls out a predicted latent pyramid,
\[
\{z_{1:T_{\mathrm{in}}}^{\ell}\}_{\ell=0}^{2}
\;\xrightarrow{\mathrm{TemporalCore}}\;
\{\hat z_{1:T_{\mathrm{pred}}}^{\ell}\}_{\ell=0}^{2},
\]
and a pyramid decoder maps the predicted latents back to VIL frames:
\[
\{\hat z_{1:T_{\mathrm{pred}}}^{\ell}\}_{\ell=0}^{2}
\;\xrightarrow{\mathrm{PyramidDecoder}}\;
\hat Y.
\]
Thus, all four models operate on the same three-level latent pyramid; they differ only in the temporal core.

\begin{table}[h]
\centering
\caption{SEVIR temporal-core comparison. All models use the same encoder--decoder pyramid.}
\label{tab:sevir_core_comparison}
\begin{tabular}{lccc}
\toprule
Model & Three-level latent pyramid & Flow branches & Cross-level communication \\
\midrule
Mamba & Yes & No & No \\
FERNN & Yes & Yes & No \\
Flow-SSM & Yes & Yes & No \\
Hier Flow-SSM & Yes & Yes & Yes \\
\bottomrule
\end{tabular}
\end{table}

\textbf{Mamba.}
The Mamba baseline uses a non-flow temporal core. At each latent level \(\ell\), it maintains a recurrent state at fixed spatial coordinates,
\[
s_t^\ell(p),
\]
and updates it using input-dependent selective state-space dynamics. Since no velocity branch is introduced, the recurrent memory is not explicitly transported along candidate storm motions.

\textbf{FERNN.}
FERNN replaces the fixed-coordinate recurrence with a flow-indexed recurrent state. At each pyramid level, it maintains
\[
h_t^\ell(v,p),
\qquad v\in V,
\]
where \(V\) is the discrete translation-velocity branch set. Before the recurrent update, each branch is transported according to its velocity:
\[
\tilde h_{t-1}^{\ell,v}(p)
=
h_{t-1}^{\ell,v}(p-v).
\]
The transported state and the current latent input are then updated by a shared convolutional recurrent cell:
\[
h_t^{\ell,v}
=
\mathrm{ConvRNN}^{\ell}\!\left(
u_t^\ell,\tilde h_{t-1}^{\ell,v}
\right),
\qquad v\in V.
\]
The branch outputs are pooled over \(v\) to produce a levelwise latent prediction. FERNN therefore tests the effect of explicit flow-aligned recurrence without Mamba-style selective state-space dynamics.

\textbf{Flow-SSM.}
Flow-SSM keeps the velocity-indexed state but replaces the convolutional recurrent update with a selective state-space update. At each pyramid level,
\[
s_t^\ell(v,p),
\qquad v\in V,
\]
is maintained independently. For each branch, the previous state is transported first:
\[
\tilde s_{t-1}^{\ell,v}(p)
=
s_{t-1}^{\ell,v}(p-v).
\]
Branch-shared selective fields generated from the current latent feature \(u_t^\ell\) update all branches:
\[
s_t^{\ell,v}
=
\bar A_t^\ell\odot \mathrm{Mix}^{\ell}(\tilde s_{t-1}^{\ell,v})
+
\bar B_t^\ell u_t^\ell.
\]
A readout maps the branch states to branch outputs, and max-pooling over \(v\) gives the levelwise latent output. In contrast to Hier Flow-SSM, the three pyramid levels are updated independently and do not exchange messages inside the temporal core.

\textbf{Hier Flow-SSM.}
Hier Flow-SSM augments the flow-aligned temporal core with explicit communication across pyramid levels. At each active level, it maintains a flow-indexed state
\[
s_t^\ell(v,p),
\qquad \ell\in\{0,1,2\},\quad v\in V_\ell,
\]
where \(V_\ell\) denotes the velocity lattice used at level \(\ell\). The levelwise transported state is
\[
\tilde s_{t-1}^{\ell,v}(p)
=
s_{t-1}^{\ell,v}(p-\phi_\ell(v)),
\]
where \(\phi_\ell(v)\) is the one-step translation induced by branch \(v\) at level \(\ell\). In addition to the local Flow-SSM update, Hier Flow-SSM receives cross-level messages from connected source levels:
\[
\eta_t^\ell(v,p)
=
\sum_{k:\,k\to \ell}
K_{k\to \ell}
\!\left(s_t^k\right)(v,p),
\]
where \(K_{k\to\ell}\) denotes the scale communicator from level \(k\) to level \(\ell\). The hierarchical state update is then
\[
s_t^{\ell,v}
=
\bar A_t^\ell\odot
\mathrm{Mix}^{\ell}(\tilde s_{t-1}^{\ell,v})
+
\bar B_t^\ell u_t^\ell
+
\eta_t^\ell(v,p).
\]
The corresponding branch readout is
\[
y_t^{\ell,v}
=
C_t^\ell s_t^{\ell,v}
+
D_t^\ell u_t^\ell.
\]
Branch pooling gives a levelwise prediction,
\[
\hat z_t^\ell
=
\max_{v\in V_\ell} y_t^{\ell,v}.
\]
The predicted pyramid
\[
\{\hat z_t^0,\hat z_t^1,\hat z_t^2\}
\]
is passed to the decoder to reconstruct the VIL forecast.

This architecture makes hierarchy explicit: coarse levels summarize broad storm displacement and organization, while fine levels preserve local precipitation structure. The cross-level message term \(\eta_t^\ell\) lets coarse storm-scale information correct fine-resolution predictions and lets fine-level evidence inform higher-level latent evolution. This is the main architectural difference between Flow-SSM and Hier Flow-SSM on SEVIR.

\paragraph{Training and evaluation.}
All SEVIR models are trained under the same forecasting protocol. The main training setting is \(8\to8\): the model observes \(8\) past VIL frames and predicts the next \(8\) frames. We train each model for \(30\) epochs using AdamW with learning rate \(10^{-4}\). The training objective is the mean absolute error on the predicted VIL sequence:
\[
\mathcal{L}_{\mathrm{train}}
=
\frac{1}{T_{\mathrm{pred}}HW}
\sum_{t=1}^{T_{\mathrm{pred}}}
\|\hat Y_t-Y_t\|_1.
\]
The best checkpoint is selected by validation loss.

At evaluation time, we report the matched \(8\to8\) setting and an additional longer \(12\to12\) setting. The notation \(12\to12\) means that the model scans \(12\) observed context frames and rolls out \(12\) future frames using the same autoregressive forecasting interface. This evaluates whether the learned temporal core remains stable under a longer context and prediction horizon.

We report threshold-based nowcasting metrics on the original VIL scale. Since models are trained with normalized VIL values,
\[
Z_{\mathrm{norm}}=Z/255,
\]
the predictions are mapped back to raw VIL units before computing threshold scores. Following the main text, we report \(\mathrm{CSI}_{74}\) and \(\mathrm{CSI}_{133}\), where \(\mathrm{CSI}_{133}\) emphasizes stronger convective regions. All models use the same train/validation/test splits, normalization, checkpoint selection rule, and evaluation pipeline.

\paragraph{Additional reconstruction results and hierarchy probes.}
In addition to threshold-based CSI scores in the main text, we report raw-scale VIL MSE in Table~\ref{tab:sevir_mse_appendix}. MSE complements CSI by measuring global reconstruction error over all pixels, while CSI focuses on thresholded precipitation regions.

\begin{table}[h]
\centering
\caption{Additional SEVIR reconstruction results. We report raw-scale VIL MSE; lower is better.}
\label{tab:sevir_mse_appendix}
\begin{tabular}{lccc}
\toprule
Model & $8\to8$ & $10\to10$ & $12\to12$ \\
\midrule
Mamba & 241.88 & 323.40 & 389.15 \\
FERNN & 203.23 & 283.35 & 344.65 \\
Flow-SSM & 213.83 & 294.88 & 355.88 \\
Hier Flow-SSM & 209.82 & 290.05 & 350.50 \\
\bottomrule
\end{tabular}
\end{table}

We further probe the hierarchy module in Hier Flow-SSM. Let \(\hat z_0^\ell\) denote the predicted latent at scale \(\ell\) before applying the hierarchical correction, and let \(\Delta_e\) denote the additive correction from a hierarchy path \(e\). The hierarchy-corrected latent can be written as
\[
\hat z_{\mathrm{hier}}^\ell
=
\hat z_0^\ell
+
\sum_{e:\,\mathrm{dst}(e)=\ell}\Delta_e .
\]
We use three diagnostics. First, counterfactual removal decodes the prediction after removing all hierarchy paths. We measure the output change by
\[
\mathrm{OutputDelta}
=
\frac{
\|\hat Y_{\mathrm{normal}}-\hat Y_{\mathrm{zero}}\|_2
}{
\|\hat Y_{\mathrm{normal}}\|_2
}.
\]
Second, target alignment measures whether a correction points toward the target latent residual:
\[
\mathrm{Align}(e)
=
\cos\!\left(
\Delta_e,\;
z_{\mathrm{gt}}^{\ell(e)}-\hat z_0^{\ell(e)}
\right),
\qquad
\ell(e)=\mathrm{dst}(e).
\]
Third, spatial localization measures whether correction magnitude concentrates near current prediction-error regions:
\[
\mathrm{SpatialCorr}(e)
=
\mathrm{corr}\!\left(
|\Delta_e(p)|,\;
|\hat Y(p)-Y(p)|
\right).
\]

\begin{table}[h]
\centering
\caption{Hierarchy probe diagnostics for Hier Flow-SSM. The probes test whether hierarchical corrections affect the output, align with target residuals, and localize around error-prone regions. All metrics are evaluated over mixed-length protocols \((5\to5, 8\to8, 10\to10, 12\to12)\), and the table reports the weighted aggregate results.}
\label{tab:sevir_hierarchy_probe}
\begin{tabular}{llc}
\toprule
Probe & Metric & Value \\
\midrule
Remove hierarchy paths
& OutputDelta; MSE; CSI$_{133}$
& $0.106;\ 177.4{\to}181.8;\ 0.301{\to}0.277$ \\
Coarsest self correction
& Target alignment
& $0.083$ \\
Total fine-scale correction
& Spatial corr. with error
& $0.390$ \\
Cross-scale path $2\to1$
& Spatial corr. with error
& $0.317$ \\
\bottomrule
\end{tabular}
\end{table}

These probes show that the hierarchy is not only a passive architectural addition. Removing all hierarchical paths changes the decoded forecast and degrades both raw MSE and strong-echo CSI, while the retained corrections show positive target alignment and spatial concentration near prediction-error regions.

\subsection{Computational Resources}
\label{app:compute_resources}

All experiments reported in this paper were conducted on a shared public cluster
equipped with NVIDIA H100 GPUs, each with 80GB of GPU memory. All reported
models and training protocols fit on a single H100 GPU. 

For Moving and Rotating MNIST, the \(10\to10\) protocols were trained in
approximately 7 hours, while the longer \(10\to50\) protocols required
approximately 12 hours due to the larger memory and rollout cost. For KTH action
recognition, training was substantially lighter: each model was trained in
approximately 1 hour, and all six reported runs can be completed in about 7 hours.
For SEVIR VIL nowcasting, all non-hierarchical models were trained in roughly
10 hours. Hierarchical Flow-Mamba required approximately 17 hours under a similar
parameter budget, mainly due to the additional cross-scale communication
operations.

The current implementation uses standard PyTorch operations for the hierarchical
communication and scan updates. We expect that a fused implementation with custom
CUDA kernels, especially for the scan and cross-scale communication operations,
would substantially improve both training and inference efficiency.

\end{document}